\documentclass{article}

\usepackage{microtype}
\usepackage{graphicx}
\usepackage{subcaption}
\usepackage{booktabs}
\usepackage{multirow}
\usepackage{enumitem}
\usepackage{hyperref}

\usepackage[preprint]{icml2026}
\usepackage{colortbl}

\expandafter\def\expandafter\UrlBreaks\expandafter{\UrlBreaks
  \do\a\do\b\do\c\do\d\do\e\do\f\do\g\do\h\do\i\do\j\do\k\do\l\do\m
  \do\n\do\o\do\p\do\q\do\r\do\s\do\t\do\u\do\v\do\w\do\x\do\y\do\z
  \do\A\do\B\do\C\do\D\do\E\do\F\do\G\do\H\do\I\do\J\do\K\do\L\do\M
  \do\N\do\O\do\P\do\Q\do\R\do\S\do\T\do\U\do\V\do\W\do\X\do\Y\do\Z
  \do\0\do\1\do\2\do\3\do\4\do\5\do\6\do\7\do\8\do\9\do\/\do-\do\_\do\.}
\usepackage{amsmath,amssymb,mathtools,amsthm}
\usepackage[capitalize,noabbrev]{cleveref}

\graphicspath{{figures/}}

\theoremstyle{plain}

\newtheorem{proposition}{Proposition}[section]

\newtheorem{corollary}{Corollary}[section]
\theoremstyle{definition}

\theoremstyle{remark}
\newtheorem{remark}{Remark}[section]

\icmltitlerunning{Variance-Restored Right-Whitening for Continual Low-Rank LLM Adaptation}

\makeatletter
\renewcommand{\ICML@preprint}{\textit{Preprint.} Code: \href{https://github.com/legend91019/VR_WhitenLoRA}{github.com/legend91019/VR\_WhitenLoRA}.}
\makeatother

\begin{document}

\icmlsetsymbol{corr}{*}

\twocolumn[
\icmltitle{Variance-Restored Associative Right-Whitening for\texorpdfstring{\\}{ }Continual Low-Rank Adaptation of Large Language Models}

\begin{icmlauthorlist}
\icmlauthor{YongShun Wang}{xmu}
\icmlauthor{Yong Ma}{rapid,corr}
\end{icmlauthorlist}

\icmlaffiliation{xmu}{Xiamen University}
\icmlaffiliation{rapid}{RapidAI}

\icmlcorrespondingauthor{Yong Ma}{Znsoft@163.com}

\icmlkeywords{Continual Learning, Large Language Models, Low-Rank Adaptation, Matrix Sketching, Activation Whitening}

\vskip 0.3in
]

\printAffiliationsAndNotice{\textsuperscript{*}Corresponding author. }

\begin{abstract}
Rehearsal-free continual low-rank adaptation (LoRA) of large language models (LLMs) with static backbone merging must curb forgetting without eroding foundational skills such as mathematical reasoning. Parameter-space heuristics ignore historical input geometry, whereas dense input-covariance whitening demands $30.5$\,GiB of persistent state on $8\text{B}$ models and freezes $\mathbf{A}_t$, limiting plasticity. We first show that compressing historical second moments via rank-$k$ Frequent-Directions (FD) triggers a \emph{truncated outlier-variance trap}: repeated shrinkage leaves $64.0\%$ to $74.8\%$ of coordinate variance uncaptured in wide SwiGLU \texttt{down\_proj} layers across 15-task streams ($>\!73\%$ even unclipped), exposing high-variance residual coordinates under binary nullspace or isotropic sketches. We propose \textbf{\textsc{VR-WhitenLoRA}}, which maintains four shared-stream $(k+1)d_{\mathrm{in}}$ sketches per block ($211.2$\,MiB on \texttt{Llama-3.1-8B}, $147.8\times$ smaller), restores uncaptured diagonal residuals via exact post-clipping moments into a surrogate-isometric right-whitener, and folds whitening into trainable weights via associativity in $\mathcal{O}(r k d_{\mathrm{in}})$ FLOPs ($<\!16$\,GiB peak VRAM, $\le\!0.6\%$ step overhead, zero inference cost). On $8\text{B}$, \textsc{VR-WhitenLoRA} wins $3/3$ \textbf{Standard CL} orders over published baselines ($77.82\%$) and anchors the $<\!24$\,GiB Pareto frontier between \textbf{TRACE OP} ($66.08\%$, matching \textsc{MTL} at $65.74\%$) and post-merge \textbf{GSM8K} ($66.40\%$, $+39.8$\,pp over \textsc{IncLoRA} and $+6.2\text{--}7.8$\,pp over un-restored sketches, closing half the gap to $30.5$\,GiB dense whitening), while improving $1\text{B}$/$3\text{B}$ \textbf{GSM8K} retention, lifting \texttt{Muon} to $70.80\%$ \textbf{GSM8K} ($+14.4$\,pp), and trading $\sim\!1$\,pp $r=8$ classification plasticity for $r=32$ stability.

\end{abstract}

\section{Introduction}
\label{sec:intro}

Continual post-training of instruction-tuned LLMs \citep{grattafiori2024llama,qwen2024qwen2} seeks to acquire sequential capabilities without replaying historical data, routing by task ID, or inflating latency \citep{kirkpatrick2016overcoming,wang2023trace}. Low-Rank Adaptation (LoRA; \citealp{hu2021lora}) fits this setting because updates $\Delta\mathbf{W}_t = \frac{\alpha}{r}\mathbf{B}_t\mathbf{A}_t$ merge linearly into pretrained weights ($\mathbf{W}_t = \mathbf{W}_{t-1} + \Delta\mathbf{W}_t$). Yet in decoder LLMs---where adaptation concentrates in wide feed-forward layers \citep{biderman2024lora} sharing one vocabulary head---sequential merging risks both task forgetting and erosion of foundational chain-of-thought math reasoning.

\begin{figure*}[!t]
\begin{center}
\includegraphics[width=0.82\textwidth]{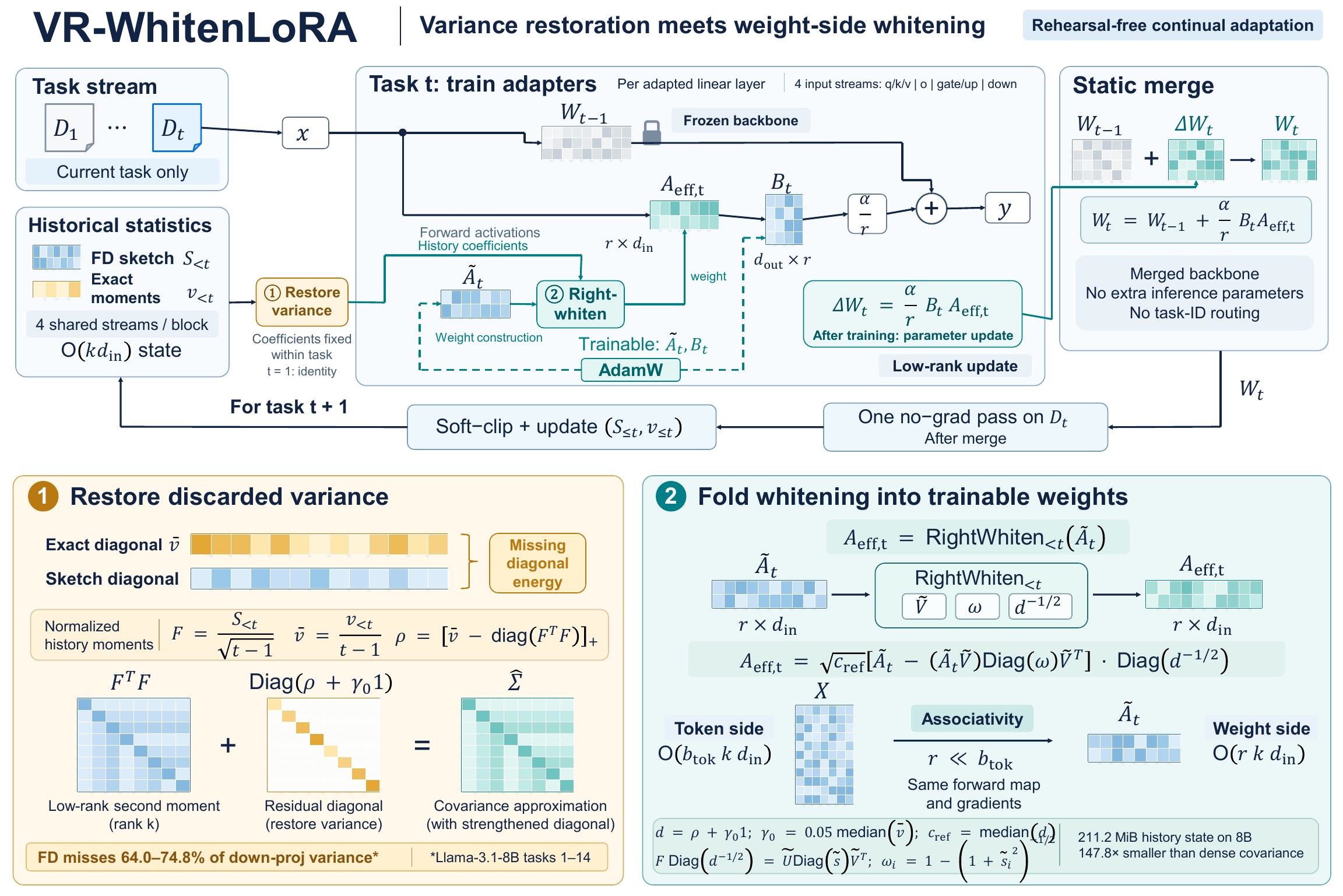}
\end{center}
\caption{Overview of \textsc{VR-WhitenLoRA}. \textbf{Top:} Rehearsal-free adaptation across four shared streams per block (\texttt{q/k/v}, \texttt{o}, \texttt{gate/up}, \texttt{down}), training $(\widetilde{\mathbf{A}}_t, \mathbf{B}_t)$ with \texttt{AdamW}, statically merging $\Delta\mathbf{W}_t = \frac{\alpha}{r}\mathbf{B}_t\mathbf{A}_{\mathrm{eff},t}$ with zero inference cost, and updating $(\mathbf{S}_{\le t}, \mathbf{v}_{\le t})$ in one no-grad pass. \textbf{(1) Restore variance:} Non-negative residual $\boldsymbol{\rho}_{<t} = [\bar{\mathbf{v}}_{<t} - \operatorname{diag}(\mathbf{F}_{<t}^\top\mathbf{F}_{<t})]_+$ from exact moments $\bar{\mathbf{v}}_{<t}$ remedies the $64.0\%\text{--}74.8\%$ \texttt{down\_proj} variance dropped by FD. \textbf{(2) Weight-side folding:} Associativity folds $\operatorname{RightWhiten}_{<t}(\widetilde{\mathbf{A}}_t)$ onto $[r, d_{\mathrm{in}}]$ in $\mathcal{O}(r k d_{\mathrm{in}})$ FLOPs ($211.2$\,MiB on $8\text{B}$, $147.8\times$ smaller than dense covariance).}
\label{fig:overview}
\end{figure*}

Rehearsal-free continual LoRA faces a trilemma among \emph{input-geometry awareness}, \emph{single-GPU memory scalability}, and \emph{dual-factor plasticity}. Without input geometry, parameter-space methods split on \texttt{Llama-3.1-8B} \textbf{TRACE}: plastic merging collapses \textbf{GSM8K} from $78.0\%$ to $26.6\%\text{--}30.0\%$ (\textsc{IncLoRA}; \textsc{CoDyRA}, \citealp{lu2024take}), whereas $\mathcal{O}(T)$ orthogonal pools (\textsc{O-LoRA}, \citealp{wang2023orthogonal}; cf.\ \textsc{SD-LoRA}, \citealp{wu2025lora}) and $1/\sqrt{t}$ scaling (\textsc{SLAO}, \citealp{qiao2025merge}) retain reasoning at the cost of under-fitting target tasks ($62.2\%\text{--}62.4\%$ \textbf{OP} vs.\ $64.3\%$ \textsc{IncLoRA}). Input-aware methods curb drift via nullspaces (\textsc{InfLoRA}; \citealp{liang2024inflora}; \textsc{SPACE-LoRA}; \citealp{yoo2026space}) or dense Gram whitening (\textsc{MLoRA}; \citealp{liu2026mlora}; \textsc{BISECT}; \citealp{saliencro2026bisect}). Yet $\mathcal{O}(d_{\mathrm{in}}^2)$ SwiGLU matrices ($d_{\mathrm{in}} = 14{,}336$) need $30.5\text{--}61$\,GiB ($>\!24$\,GiB GPU), while freezing $\mathbf{A}_t$ curbs feature learning \citep{hayou2024lora,ye2026frozen} and post-step overwrites misalign momentum \citep{wang2026bilinear}.

To navigate this trade-off in $\mathcal{O}(k d_{\mathrm{in}})$ memory, we establish two mechanistic findings in decoder LLMs. First, rank-$k$ Frequent-Directions (FD; \citealp{ghashami2016frequent}) triggers a \emph{truncated outlier-variance trap}, leaving $64.0\%$ ($t=1$) to $74.8\%$ ($t=14$) of coordinate variance uncaptured in SwiGLU \citep{shazeer2020glu} \texttt{down\_proj} streams (\cref{fig:e2_mechanism}b); causal permutation and single-stream interventions show reasoning protection stems from coordinate-aligned residual scaling concentrated in outlier-heavy \texttt{down\_proj} \citep{dettmers2022llm,sun2024massive}. Second, controlled comparisons across \texttt{AdamW} and polar \texttt{Muon}/\texttt{NS}$_5$ \citep{liu2025muon,sincari2026muon,liu2026mlora,cesista2026lora} confirm right-whitening lifts \emph{both} optimizers, whereas QR-frozen $\mathbf{A}_t$ and two-sided tangent \texttt{NS}$_5$ collapse (\cref{fig:e3_spectral}).

We propose \textbf{Variance-Restored Associative Right-Whitening (\textsc{VR-WhitenLoRA})} (\cref{fig:overview}). Four shared block streams track a $T$-invariant rank-$k$ FD sketch plus an exact post-clipping diagonal second-moment vector ($211.2$\,MiB on $8\text{B}$ at $k=64$). At task $t$, \textsc{VR-WhitenLoRA} restores diagonal residual $\boldsymbol{\rho}_{<t}$ \citep{voss2026variance} into $\widehat{\boldsymbol{\Sigma}}_{<t}$ and folds the right-whitener via associativity into $\mathbf{A}_{\mathrm{eff},t} = \operatorname{RightWhiten}_{<t}(\widetilde{\mathbf{A}}_t)$ in $\mathcal{O}(r k d_{\mathrm{in}})$ FLOPs during \texttt{AdamW} training \citep{loshchilov2017decoupled} and static merging. Across $220+$ runs on $1\text{B}\text{--}8\text{B}$ models, our contributions are:
\begin{itemize}[leftmargin=*, itemsep=1pt, topsep=2pt]
    \item \textsc{VR-WhitenLoRA}, a $(k+1)d_{\mathrm{in}}$ right-whitening operator with exact surrogate isometry (\cref{prop:isometry}), $\mathcal{O}(r k d_{\mathrm{in}})$ per-step cached folding, $15.78$\,GiB peak VRAM ($<\!24$\,GiB), $\le\!0.6\%$ step cost, and zero inference cost.
    \item $32$-layer diagnostics and causal ablations (\textsc{Diagonal-Only}, \textsc{Shuffled-$\boldsymbol{\rho}$}, \textsc{Down-Only $\boldsymbol{\rho}$}) calibrating drift ($\eta_{\mathrm{drift}}\!:\! 34.95\times\!\to\!0.86$; true \texttt{down\_proj} drift $2.00\!\to\!0.52\!\to\!0.37$) and ruling out norm/clip/init confounds.
    \item Strong $1\text{B}/3\text{B}/8\text{B}$ retention--plasticity trade-offs: on $8\text{B}$, $3/3$ \textbf{Standard CL} wins over published baselines ($77.82\%$), $<\!24$\,GiB Pareto-leading $66.08\%$ \textbf{TRACE OP} with $66.40\%$ \textbf{GSM8K} ($70.80\%$ \texttt{Muon}, $+6.2$\,pp over \textsc{Iso-FD}), and $+4.06$\,pp $r\!=\!32$ scaling.
\end{itemize}

\section{Related Work}
\label{sec:related}

\paragraph{Subspace and Factor-Constrained Continual LoRA.}
Gradient projection began in full-parameter CL \citep{lopezpaz2017gradient,saha2021gradient,liang2023adaptive}. In PEFT, orthogonal pools (\textsc{O-LoRA}; \citealp{wang2023orthogonal}; \textsc{CLoRA}; \citealp{lu2025controlled}; \textsc{SD-LoRA}; \citealp{wu2025lora}; \textsc{CL-LoRA}; \citealp{he2025cllora}) and shared subspaces (\textsc{Share}; \citealp{kaushik2026shared}) maintain $\mathcal{O}(T r d_{\mathrm{in}})$ factors or unmerged coefficients, alongside fixed bases \citep{zhu2025bilora,wang2025plan}, denoising (\textsc{SLoRA}; \citealp{yang2026slora}), switching \citep{cheng2025continuous}, and task-free \textsc{Online-LoRA} \citep{wei2025online}. Input-aware methods freeze $\mathbf{A}_t$ in DualGPM complements (\textsc{InfLoRA}; \citealp{liang2024inflora}; \citealp{pham2026learning,qiu2025splitlora,luo2026keeplora,li2026energy}) or size nullspaces via $\mathcal{O}(d_{\mathrm{in}}^2)$ Gram/Fisher matrices with post-step overwrites (\textsc{SPACE-LoRA}; \citealp{yoo2026space}), yet adaptive steps leave nullspaces, overwrites misalign momentum \citep{wang2026bilinear}, and prefix projection leaves $(d_{\mathrm{in}}\!-\!k)$ tail variance unscaled (\cref{tab:taxonomy}).

\paragraph{Continual Merging, Regularization, and System Boundaries.}
Unlike rehearsal buffers (corpus/privacy cost) or routed/latent banks (\textsc{DATA}; \citealp{liao2025data}; \textsc{ProCL}; \citealp{le2026continual}) altering inference routing, static merging preserves base inference \citep{ilharco2023editing,yadav2023ties} across rank--forgetting trade-offs \citep{biderman2024lora,steele2026subspace}. Fisher/Laplace penalties (\textsc{EWC}; \citealp{kirkpatrick2016overcoming}; \textsc{EWC-LoRA}; \citealp{zheng2026revisiting}; \textsc{LaLoRA}; \citealp{sliwa2025mitigating}; \citealp{qiu2025train,gu2026modulating}) and \textsc{PaLoRA} \citep{li2026palora} need $\ge\!\mathcal{O}(d_{\mathrm{out}}d_{\mathrm{in}})$ state ($13.0$\,GiB) without input covariance, while input-agnostic merging \citep{liu2026when,qiao2025merge,yu2026pmlora,yin2026chainlora,zhang2023adalora,lu2024take,liu2026rasp} exposes \textbf{GSM8K} channels.

\paragraph{Activation Whitening, Sketching, and Spectral Optimization.}
Prior studies examine LoRA step asymmetry \citep{hayou2024lora}, single-task whitening \citep{zhu2026mitigating}, frozen-$\mathbf{A}_t$ $\mathcal{O}(d_{\mathrm{in}}^2)$ bases (\textsc{CorDA}; \citealp{yang2024corda}; two-sided Fisher \textsc{FCCA}; \citealp{ye2026frozen}; \textsc{TLoRA}; \citealp{lin2026tlora}), and dense continual Gram whitening (\textsc{MLoRA}; \citealp{liu2026mlora}; \textsc{BISECT}; \citealp{saliencro2026bisect}), where freezing $\mathbf{A}_t$ curbs plasticity (\cref{tab:ablation_opt}b). Optimizer preconditioning---FD-Shampoo (\textsc{Sketchy}; \citealp{feinberg2023sketchy}), tangent alignment (\textsc{LoRA-Pro}; \citealp{wang2025lora}; \textsc{ISO-LoRA}; \citealp{zhu2026rankefficient}, unlike \textsc{Iso-FD}), dual whitening (\textsc{Zeta}; \citealp{chen2026zeta}), spectral penalties \citep{chen2026hip,sawada2026maximizing,gu2026spectral}, and polar \texttt{Muon} \citep{liu2025muon,cesista2026lora,ghosh2026polora,andriianov2026lora,anson2026approximate,lu2026muon,sincari2026muon}---preconditions \emph{current-task} gradients without bounding historical drift $\mathcal{I}_{<t}(\Delta\mathbf{W}_t)$. Unlike closed-form ridge heads on frozen features \citep{voss2026variance}, we couple shared-stream FD \citep{liberty2012simple,ghashami2016frequent,luo2017online} with associative $\mathcal{O}(r k d_{\mathrm{in}})$ right-whitening in trainable $(\mathbf{B}_t,\widetilde{\mathbf{A}}_t)$ across \texttt{AdamW}/\texttt{Muon}.

\section{Preliminaries and Methodology}
\label{sec:method}

\subsection{Problem Formulation: Merged Continual LoRA}
\label{sec:setup}

Consider a pretrained causal LLM with frozen linear weights $\{\mathbf{W}_0^{(\ell,m)}\}$ across $L$ blocks and $7$ projections per block $m \in \{\texttt{q},\texttt{k},\texttt{v},\texttt{o},\texttt{gate},\texttt{up},\texttt{down}\}$, adapting sequentially to tasks $\mathcal{T}_1,\dots,\mathcal{T}_T$ with datasets $\mathcal{D}_t$ under strict \emph{rehearsal-free}, \emph{task-ID-free}, and \emph{static linear merging} constraints \citep{wang2023orthogonal,lu2024take,qiao2025merge}. Entering task $t$ with merged weight $\mathbf{W}_{t-1} \in \mathbb{R}^{d_{\mathrm{out}}\times d_{\mathrm{in}}}$, LoRA \citep{hu2021lora} trains $\mathbf{B}_t \in \mathbb{R}^{d_{\mathrm{out}}\times r}$ and $\widetilde{\mathbf{A}}_t \in \mathbb{R}^{r\times d_{\mathrm{in}}}$ ($s = \alpha / r$), merging $\mathbf{W}_t = \mathbf{W}_{t-1} + \Delta\mathbf{W}_t$ with $\Delta\mathbf{W}_t = s\mathbf{B}_t\mathbf{A}_{\mathrm{eff},t}$. For historical non-padding token inputs $\mathbf{X}_\tau \in \mathbb{R}^{N_\tau\times d_{\mathrm{in}}}$ ($\tau < t$) with uncentered second moment $\boldsymbol{\Sigma}_{<t} = \frac{1}{t-1}\sum_{\tau=1}^{t-1} \frac{1}{N_\tau}\mathbf{X}_\tau^\top \mathbf{X}_\tau$, mean-squared output drift on prior tasks is
\begin{equation}
\label{eq:output_drift}
\begin{aligned}
\mathcal{I}_{<t}(\Delta\mathbf{W}_t) &= \mathbb{E}_{\mathbf{x}\sim\mathcal{D}_{<t}}\!\left[\|\Delta\mathbf{W}_t \mathbf{x}\|_2^2\right] \\
&= \operatorname{tr}\!\left(\Delta\mathbf{W}_t \boldsymbol{\Sigma}_{<t} \Delta\mathbf{W}_t^\top\right).
\end{aligned}
\end{equation}
Row-orthogonality penalties \citep{wang2023orthogonal} miss anisotropic $\boldsymbol{\Sigma}_{<t}$, while dense $\boldsymbol{\Sigma}_{<t}$ \citep{liu2026mlora,saliencro2026bisect} needs $31{,}232$\,MiB on \texttt{Llama-3.1-8B} ($d_{\mathrm{in}}\!=\!14{,}336$), exceeding $24$\,GiB. Crucially, for bias-free projections $\Delta\mathbf{W}_t\mathbf{x}$, \cref{eq:output_drift} requires the \emph{uncentered} $\boldsymbol{\Sigma}_{<t}$ identically (centering leaves mean drift $\|\Delta\mathbf{W}_t\boldsymbol{\mu}_{<t}\|_2^2$ unconstrained) and carries an $\mathbf{I}_{d_{\mathrm{out}}}$ output metric rather than two-sided Fisher curvature \citep{ye2026frozen}, so right-whitening alone yields exact drift isometry without output distortion.

\begin{figure*}[!t]
\begin{center}
\includegraphics[width=0.84\textwidth]{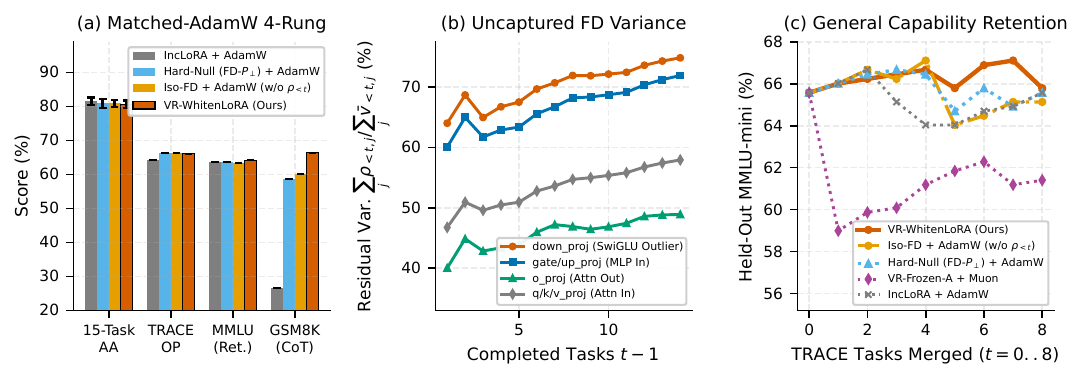}
\end{center}
\caption{Matched-\texttt{AdamW} analysis on \texttt{Llama-3.1-8B-Instruct}. \textbf{(a)} 4-rung ladder ($211.2$\,MiB; \textbf{O4--O6} \& canonical \textbf{TRACE}) isolating $+6.20\text{--}7.80$\,pp \textbf{GSM8K} gain from $\boldsymbol{\rho}_{<t}$. \textbf{(b)} \textbf{15-Task} (\textbf{O4--O6} mean) uncaptured FD variance ($64.00\% \to 74.83\%$) in \texttt{down\_proj}. \textbf{(c)} \textbf{MMLU-mini} trajectory across canonical \textbf{TRACE}.}
\label{fig:e2_mechanism}
\end{figure*}

\subsection{The Truncated Outlier-Variance Trap in SwiGLU}
\label{sec:trap}

Rank-$k$ Frequent-Directions (FD; \citealp{liberty2012simple,ghashami2016frequent}) compresses $\boldsymbol{\Sigma}_{<t}$ into $\mathbf{S}_{<t} \in \mathbb{R}^{k\times d_{\mathrm{in}}}$ ($k \ll d_{\mathrm{in}}$) by shrinking buffer singular values via $\sigma_i^2 \leftarrow \max(\sigma_i^2 - \sigma_{k+1}^2, 0)$. While FD bounds spectral error for $\mathbf{F}_{<t} = \mathbf{S}_{<t}/\sqrt{t-1}$, gated SwiGLU products \citep{shazeer2020glu} produce heavy-tailed axis-aligned activations \citep{dettmers2022llm,sun2024massive}. Because each truncation subtracts $\sigma_{k+1}^2\mathbf{V}_k\mathbf{V}_k^\top$ while discarding modes $>k$, cumulative shrinkage in wide \texttt{down\_proj} ($d_{\mathrm{in}}=14{,}336, k=64$) leaves \textbf{64.0\%} ($t=1$) to \textbf{74.8\%} ($t=14$) of diagonal variance uncaptured across Orders~4--6 (\cref{fig:e2_mechanism}b); offline $32$-layer diagnostics confirm even \emph{unclipped} streams lose $73.8\%$ (\textbf{TRACE}) and $73.5\%$ (\textbf{15-Task}) of \texttt{down\_proj} variance ($80.7\%$ median; \cref{tab:app_surrogate_diag}). Binary projection (\textsc{Hard-Null}, $\widetilde{\mathbf{A}}_t(\mathbf{I} - \mathbf{V}_k\mathbf{V}_k^\top)$) and isotropic tail whitening (\textsc{Iso-FD}, $\mathbf{F}_{<t}^\top\mathbf{F}_{<t} + \gamma_0\mathbf{I}$) give all $d_{\mathrm{in}}-k$ residual coordinates unit gain, leaving outlier channels unattenuated.

\subsection{Variance-Restored Associative Right-Whitening}
\label{sec:vr_whiten}

\paragraph{Shared-Stream Coupling and Streaming Sketching.}
Within each Transformer block, the seven projections share only \emph{four} distinct input activations: $\texttt{attn\_in}$ ($\texttt{q},\texttt{k},\texttt{v}$), $\texttt{o\_in}$ ($\texttt{o}$), $\texttt{mlp\_in}$ ($\texttt{gate},\texttt{up}$), and $\texttt{down\_in}$ ($\texttt{down}$). After merging task $\tau$, one gradient-free forward pass (skipping vocabulary logits) estimates a streaming median token norm $m_\tau$ and soft-clips each valid token $\mathbf{x}_j \in \mathbb{R}^{d_{\mathrm{in}}}$ as a default safeguard against extreme attention-sink spikes \citep{xiao2023efficient,sun2024massive} (\cref{tab:ablation_opt}c):
\begin{equation}
\label{eq:soft_clip}
\tilde{\mathbf{x}}_j = \mathbf{x}_j \cdot \min\!\left(1,\, \frac{3\, m_\tau}{\|\mathbf{x}_j\|_2 + \epsilon}\right).
\end{equation}
With $\epsilon = 10^{-12}$, each stream updates in one pass (i) a rank-$k$ FP32 FD sketch $\mathbf{S}_{\le\tau} \in \mathbb{R}^{k\times d_{\mathrm{in}}}$ on normalized clipped rows and (ii) an FP32 post-clipping second-moment accumulator $\mathbf{v}_{\le\tau} \leftarrow \mathbf{v}_{\le\tau - 1} + \frac{1}{N_\tau}\sum_{j=1}^{N_\tau} (\tilde{\mathbf{x}}_j \odot \tilde{\mathbf{x}}_j) \in \mathbb{R}_{\ge 0}^{d_{\mathrm{in}}}$. On \texttt{Llama-3.1-8B} ($L\!=\!32, k\!=\!64$), the four stream widths are $d_{\mathrm{in}} \in \{4{,}096, 4{,}096, 4{,}096, 14{,}336\}$ ($\sum_{s=1}^4 d_{\mathrm{in}}^{(s)} = 26{,}624$), giving $32 \times (64+1) \times 26{,}624 \times 4\text{\,B} = 211.25$\,MiB total FP32 state ($\mathbf{v}_{\le\tau}$ adds $1/k = 1.56\%$; \cref{app:impl_details}).

\paragraph{Diagonal Variance Restoration and Associative Folding.}
Before task $t \ge 2$, let $\mathbf{F}_{<t} = \mathbf{S}_{<t}/\sqrt{t-1}$ and $\bar{\mathbf{v}}_{<t} = \mathbf{v}_{<t}/(t-1)$. Extending analytic-head variance recovery \citep{voss2026variance}, we restore the uncaptured diagonal residual (\cref{fig:overview}, Step~1):
\begin{equation}
\label{eq:diag_restore}
\begin{aligned}
\boldsymbol{\rho}_{<t} &= \big[\bar{\mathbf{v}}_{<t} - \operatorname{diag}(\mathbf{F}_{<t}^\top\mathbf{F}_{<t})\big]_+, \\
\mathbf{d}_{<t} &= \boldsymbol{\rho}_{<t} + \gamma_0\mathbf{1}, \quad \mathbf{D}_{<t} = \operatorname{Diag}(\mathbf{d}_{<t}),
\end{aligned}
\end{equation}
with scale-free damping $\gamma_0 = \beta_0 \operatorname{median}(\bar{\mathbf{v}}_{<t})$ ($\beta_0 = 0.05$) and scale-preserving reference $c_{\mathrm{ref}} = \operatorname{median}(\mathbf{d}_{<t})$ (anchoring median tail gain to $1$ so cross-layer step sizes stay calibrated), forming $\widehat{\boldsymbol{\Sigma}}_{<t} = \mathbf{F}_{<t}^\top\mathbf{F}_{<t} + \mathbf{D}_{<t} \succ \mathbf{0}$ with diagonal coverage $\operatorname{diag}(\widehat{\boldsymbol{\Sigma}}_{<t}) \ge \bar{\mathbf{v}}_{<t} + \gamma_0\mathbf{1}$. Computing one thin SVD $\mathbf{F}_{<t}\mathbf{D}_{<t}^{-1/2} = \widetilde{\mathbf{U}}_{<t}\operatorname{Diag}(\tilde{\mathbf{s}}_{<t})\widetilde{\mathbf{V}}_{<t}^\top$ ($\widetilde{\mathbf{V}}_{<t} \in \mathbb{R}^{d_{\mathrm{in}}\times k}$) and $\omega_{<t,i} = 1 - (1 + \tilde{s}_{<t,i}^2)^{-1/2}$, we fold whitening into $\widetilde{\mathbf{A}}_t$ during training and merging (\cref{fig:overview}, Step~2) via
\begin{equation}
\label{eq:right_whiten}
\begin{aligned}
&\operatorname{RightWhiten}_{<t}(\widetilde{\mathbf{A}}_t) \\
&= \sqrt{c_{\mathrm{ref}}}\big[\widetilde{\mathbf{A}}_t \!-\! (\widetilde{\mathbf{A}}_t\widetilde{\mathbf{V}}_{<t})\operatorname{Diag}(\boldsymbol{\omega}_{<t})\widetilde{\mathbf{V}}_{<t}^\top\big]\mathbf{D}_{<t}^{-1/2},
\end{aligned}
\end{equation}
returning $\widetilde{\mathbf{A}}_1$ at $t=1$. Specializing $\widehat{\boldsymbol{\Sigma}}_{<t} = \mathbf{F}_{<t}^\top\mathbf{F}_{<t} + \mathbf{D}_{<t}$ defines our operator zoo (\cref{tab:ablation_opt}a): $\mathbf{F}_{<t}\!=\!\mathbf{0}$ yields \textsc{Diagonal-Only} ($k\!=\!0$); setting $\boldsymbol{\rho}_{<t}\!=\!\mathbf{0}$ ($\mathbf{F}_{<t}^\top\mathbf{F}_{<t} + \alpha\mathbf{I}$) recovers any isotropic-ridge Robust FD surrogate (\textsc{Iso-FD} at $\alpha\!=\!\gamma_0$, leaving $(d_{\mathrm{in}}\!-\!k)$ tail coordinates at unit gain under $c_{\mathrm{ref}}\!=\!\alpha$), while RFD's truncated-energy floor $\alpha_{\mathrm{RFD}} = \frac{1}{2}\bar{\delta}_{<t}$ \citep{luo2017online} gives \textsc{Adaptive RFD}, and $\boldsymbol{\omega}_{<t}\!=\!\mathbf{1},\mathbf{d}_{<t}\!=\!\mathbf{1}$ gives \textsc{Hard-Null}.

\begin{algorithm}[!t]
\caption{\textsc{VR-WhitenLoRA} Continual Adaptation}
\label{alg:vr_whiten}
\begin{algorithmic}[1]
\REQUIRE Pretrained $\{\mathbf{W}_0\}$, tasks $\{\mathcal{D}_1,\dots,\mathcal{D}_T\}$, $r$, $k=64$, $\beta_0=0.05$.
\STATE Initialize 4 stream sketches $(\mathbf{S}_{<1}=\emptyset, \mathbf{v}_{<1}=\mathbf{0})$ per block.
\FOR{task $t = 1, \dots, T$}
    \IF{$t \ge 2$}
        \STATE Compute $\boldsymbol{\rho}_{<t}, \mathbf{d}_{<t}, c_{\mathrm{ref}}$ (\cref{eq:diag_restore}); thin-SVD $\mathbf{F}_{<t}\mathbf{D}_{<t}^{-1/2}$ for $(\widetilde{\mathbf{V}}_{<t}, \boldsymbol{\omega}_{<t}, \mathbf{d}_{<t}^{-1/2})$.
    \ENDIF
    \STATE Init $\mathbf{B}_t \leftarrow \mathbf{0}$ and QR-orthonormal $\widetilde{\mathbf{A}}_t$ ($\widetilde{\mathbf{A}}_t\widetilde{\mathbf{A}}_t^\top = \mathbf{I}_r$).
    \FOR{each batch in $\mathcal{D}_t$}
        \STATE Fold whitened $\mathbf{A}_{\mathrm{eff},t} \leftarrow \operatorname{RightWhiten}_{<t}(\widetilde{\mathbf{A}}_t)$ (\cref{eq:right_whiten}); step \texttt{AdamW} on $(\mathbf{B}_t, \widetilde{\mathbf{A}}_t)$.
    \ENDFOR
    \STATE Merge $\mathbf{W}_t \leftarrow \mathbf{W}_{t-1} + \frac{\alpha}{r}\mathbf{B}_t \mathbf{A}_{\mathrm{eff},t}$; update $(\mathbf{S}_{\le t}, \mathbf{v}_{\le t})$ via \cref{eq:soft_clip}.
\ENDFOR
\ENSURE Merged backbone $\{\mathbf{W}_T\}$ with zero extra weights.
\end{algorithmic}
\end{algorithm}

\subsection{Isometry Guarantee, Complexity, and Optimization}
\label{sec:theory_complexity}

\begin{proposition}[Surrogate Column-Covariance Isometry and Associativity]
\label{prop:isometry}
For the variance-restored surrogate $\widehat{\boldsymbol{\Sigma}}_{<t} = \mathbf{F}_{<t}^\top\mathbf{F}_{<t} + \operatorname{Diag}(\mathbf{d}_{<t})$ ($\mathbf{d}_{<t} > \mathbf{0}$) and $\mathbf{W}_{<t} = \operatorname{RightWhiten}_{<t}(\mathbf{I}_{d_{\mathrm{in}}})$ in \cref{eq:right_whiten}:
(1) $\mathbf{W}_{<t}\widehat{\boldsymbol{\Sigma}}_{<t}\mathbf{W}_{<t}^\top = c_{\mathrm{ref}}\mathbf{I}_{d_{\mathrm{in}}}$, so $\operatorname{tr}(\Delta\mathbf{W}_t \widehat{\boldsymbol{\Sigma}}_{<t}\Delta\mathbf{W}_t^\top) = c_{\mathrm{ref}} s^2 \|\mathbf{B}_t\widetilde{\mathbf{A}}_t\|_F^2$; and
(2) for any $\mathbf{X} \in \mathbb{R}^{b_{\mathrm{tok}}\times d_{\mathrm{in}}}$, $(\mathbf{X}\operatorname{RightWhiten}_{<t}(\widetilde{\mathbf{A}}_t)^\top)\mathbf{B}_t^\top$ matches unconstrained LoRA on whitened tokens $\mathbf{X}\mathbf{W}_{<t}^\top$ in outputs and gradients while cutting whitening FLOPs from $\mathcal{O}(b_{\mathrm{tok}} k d_{\mathrm{in}})$ to $\mathcal{O}(r k d_{\mathrm{in}})$ and avoiding $\mathcal{O}(b_{\mathrm{tok}} d_{\mathrm{in}})$ activation buffers (proof and true-drift bound in \cref{app:proof_isometry}).
\end{proposition}

Geometrically, $\operatorname{RightWhiten}_{<t}$ scales high-variance coordinates by $\mathbf{D}_{<t}^{-1/2}$ and attenuates top-$k$ directions $\widetilde{\mathbf{V}}_{<t}$ without freezing subspaces. On learned \textbf{TRACE} updates (\cref{cor:surrogate_drift}, \cref{tab:app_surrogate_diag}), off-diagonal tail ratio $\|\mathbf{E}_{\mathrm{off}}\|_2/\|\boldsymbol{\Sigma}_{<t}\|_2$ stays $\le\!9.2\%$ ($7.15\%$ \texttt{down\_proj}), and $\boldsymbol{\rho}_{<t}$ calibrates drift ratio $\eta_{\mathrm{drift}}$ ($34.95\times\!\to\!0.86$) while cutting true \texttt{down\_proj} drift ($2.00\!\to\!0.52\!\to\!0.37$; $0.32$\,pp \textbf{OP} from sketch-free \textsc{Dense-Whiten-Oracle}). Under \texttt{AdamW}, $m_j/\sqrt{v_j}$ gives uniform $\mathcal{O}(\eta)$ steps in $\widetilde{\mathbf{A}}_t$ while $\mathbf{A}_{\mathrm{eff},t} = \widetilde{\mathbf{A}}_t\mathbf{W}_{<t}$ retains $d_{<t,j}^{-1/2}$ damping and weight-decay bounds (\cref{rem:adamw_coupling}). Because $\mathbf{F}_{<t}\mathbf{D}_{<t}^{-1/2} \in \mathbb{R}^{64\times d_{\mathrm{in}}}$ has $k \ll d_{\mathrm{in}}$, each thin SVD reduces via one FP32 GPU GEMM to a tiny $64\times 64$ Gram eigensolve ($41.9$\,GFLOPs across all $128$ streams, $0.17$\,s or $1.3$\,ms/stream inside the $12.1$\,s pass on one RTX~6000~Ada), while $\mathbf{A}_{\mathrm{eff},t}$ caching keeps step overhead $\le 0.6\%$ at zero inference cost (\cref{app:impl_details}).

\section{Experiments}
\label{sec:experiments}

\begin{table*}[!t]
\caption{Main results on \texttt{Llama-3.1-8B-Instruct} ($7$ modules, $r=8, \alpha=16$). \textbf{Std-CL} (\textbf{O1--O3}) and \textbf{15-Task} (\textbf{O4--O6}) show mean$_{\pm\text{SD}}$ (\cref{tab:app_orders_8b}); \textbf{TRACE} \citep{wang2023trace} reports \textbf{OP}, \textbf{Fgt}, and post-merge \textbf{MMLU}/\textbf{GSM8K}. \textbf{State}: 15-Task end (\textbf{TRACE} in \cref{fig:e1_pareto}b, \cref{tab:overhead_24g}). $^\dagger$15-Task: Order~4 only. Published $<\!24$\,GiB top-2: \textbf{bold}/\underline{underlined} (FD ablations in \cref{tab:ablation_opt}a).}
\label{tab:main_8b}
\vskip 0.06in
\begin{center}
\begin{small}
\setlength{\tabcolsep}{3.8pt}
\resizebox{\textwidth}{!}{%
\begin{tabular}{l r cc ccc cc cc}
\toprule
 & \textbf{State} & \multicolumn{2}{c}{\textbf{Standard CL (O1--O3)}} & \multicolumn{3}{c}{\textbf{15-Task Stream (O4--O6)}} & \multicolumn{2}{c}{\textbf{8-Task TRACE}} & \multicolumn{2}{c}{\textbf{Post-TRACE Retention}} \\
\cmidrule(lr){3-4} \cmidrule(lr){5-7} \cmidrule(lr){8-9} \cmidrule(lr){10-11}
\textbf{Method} & \textbf{(MiB)}$\downarrow$ & \textbf{AA}$\uparrow$ & \textbf{BWT}$\uparrow$ & \textbf{AA}$\uparrow$ & \textbf{BWT}$\uparrow$ & \textbf{LA}$\uparrow$ & \textbf{OP}$\uparrow$ & \textbf{Fgt}$\downarrow$ & \textbf{MMLU}$\uparrow$ & \textbf{GSM8K}$\uparrow$ \\
\midrule
\multicolumn{11}{l}{\emph{Reference bounds \& unconstrained $>24$\,GiB dense-covariance oracle}} \\
Zero-Shot Pretrained
   & 0.0 
   & ---
   & ---
   & ---
   & ---
   & ---
   & 32.52 
   & 0.00 
   & 64.74 
   & 78.00 
  \\
Multi-Task Joint (\textsc{MTL})
   & 0.0 
   & 78.66 
   & +0.00 
   & 84.75 
   & +0.00 
   & 84.75 
   & 65.74 
   & 0.00 
   & 63.45 
   & 61.40 
  \\
\textsc{Dense-Whiten-Oracle}$^\dagger$ (30.5\,GiB)
   & 31232.0 
   & ---
   & ---
   & 80.92 
   & +1.37 
   & 79.64 
   & 66.40 
   & 0.19 
   & 63.92 
   & 72.40 
  \\
\midrule
\multicolumn{11}{l}{\emph{Rehearsal-free continual LoRA methods ($<24$\,GiB single-GPU budget, static merge)}} \\
\textsc{IncLoRA} + \texttt{AdamW}
   & 0.0 
   & 76.32$_{\pm 1.14}$ 
   & -2.45$_{\pm 1.50}$ 
   & 81.53$_{\pm 1.08}$ 
   & -0.58$_{\pm 0.42}$ 
   & \underline{82.07}$_{\pm 1.17}$ 
   & 64.32 
   & 3.26 
   & 63.68 
   & 26.60 
  \\
\textsc{LoRA+} ($\eta_B\!=\!16\eta_A$) \citep{hayou2024lora}
   & 0.0 
   & 45.99$_{\pm 13.26}$ 
   & -27.14$_{\pm 12.08}$ 
   & 22.53$_{\pm 16.04}$ 
   & -37.50$_{\pm 21.16}$ 
   & 57.53$_{\pm 6.13}$ 
   & 58.17 
   & 6.70 
   & 59.30 
   & 26.80 
  \\
\textsc{IncLoRA} + \texttt{Muon} \citep{sincari2026muon}
   & 0.0 
   & 72.50$_{\pm 2.66}$ 
   & -4.16$_{\pm 3.82}$ 
   & 80.21$_{\pm 1.55}$ 
   & \underline{+0.57}$_{\pm 1.60}$ 
   & 79.68$_{\pm 1.87}$ 
   & 63.27 
   & 2.84 
   & 62.16 
   & 56.40 
  \\
\textsc{EWC-LoRA} \citep{zheng2026revisiting}
   & 13312.0 
   & 76.29$_{\pm 1.04}$ 
   & -2.27$_{\pm 0.81}$ 
   & \textbf{81.96}$_{\pm 1.35}$ 
   & +0.05$_{\pm 0.16}$ 
   & 81.91$_{\pm 1.25}$ 
   & \underline{65.10} 
   & 1.91 
   & 63.63 
   & 14.20 
  \\
\textsc{O-LoRA} \citep{wang2023orthogonal}
   & 570.0 
   & \underline{76.69}$_{\pm 0.28}$ 
   & \underline{+0.07}$_{\pm 0.47}$ 
   & 80.74$_{\pm 1.88}$ 
   & -1.07$_{\pm 1.51}$ 
   & 81.74$_{\pm 0.79}$ 
   & 62.38 
   & 2.51 
   & \textbf{64.85} 
   & \textbf{69.60} 
  \\
\textsc{InfLoRA} \citep{liang2024inflora}
   & 1636.1 
   & 74.25$_{\pm 2.52}$ 
   & +0.02$_{\pm 0.49}$ 
   & 78.05$_{\pm 4.21}$ 
   & -2.67$_{\pm 2.91}$ 
   & 80.55$_{\pm 1.50}$ 
   & 64.79 
   & \underline{0.92} 
   & 62.63 
   & 11.60 
  \\
\textsc{SLAO} \citep{qiao2025merge}
   & 160.0 
   & 76.35$_{\pm 0.18}$ 
   & -0.02$_{\pm 0.40}$ 
   & \underline{81.79}$_{\pm 0.71}$ 
   & \textbf{+1.44}$_{\pm 0.27}$ 
   & 80.45$_{\pm 0.76}$ 
   & 62.17 
   & 2.90 
   & 63.68 
   & 61.00 
  \\
\textsc{CoDyRA} \citep{lu2024take}
   & 0.0 
   & 76.25$_{\pm 1.13}$ 
   & -2.65$_{\pm 1.04}$ 
   & 81.40$_{\pm 1.10}$ 
   & -0.75$_{\pm 0.11}$ 
   & \textbf{82.10}$_{\pm 1.11}$ 
   & 64.49 
   & 2.68 
   & 63.63 
   & 30.00 
  \\
\rowcolor{gray!12}
\textbf{\textsc{VR-WhitenLoRA} (Ours)}
   & 211.2 
   & \textbf{77.82}$_{\pm 0.30}$ 
   & \textbf{+0.38}$_{\pm 0.14}$ 
   & 80.58$_{\pm 1.14}$ 
   & +0.43$_{\pm 0.90}$ 
   & 80.18$_{\pm 1.27}$ 
   & \textbf{66.08} 
   & \textbf{0.67} 
   & \underline{64.15} 
   & \underline{66.40} 
  \\
\bottomrule
\end{tabular}%
}
\end{small}
\end{center}
\end{table*}

\subsection{Experimental Setup}
\label{sec:exp_setup}

\paragraph{Benchmarks and Protocols.}
Following standard protocols \citep{wang2023orthogonal,razdaibiedina2023progressive,qiao2025merge,lu2026muon}, we evaluate:
(1) \textbf{Standard CL}: $4$ classification tasks (\texttt{DBPedia}, \texttt{Amazon}, \texttt{Yahoo}, \texttt{AGNews}; \citealp{zhang2015character}) over \textbf{Orders 1--3} ($1{,}000$/task, $1$ ep, mean$_{\pm\text{SD}}$);
(2) \textbf{15-Task} \citep{razdaibiedina2023progressive}: 5 CL, 4 GLUE \citep{wang2018glue}, 5 SuperGLUE \citep{wang2019superglue}, and \texttt{IMDB} over \textbf{Orders 4--6} ($1$ ep); and
(3) \textbf{TRACE} \citep{wang2023trace} across its canonical 8-task generative stream (\{2,1,3,2,1,2,2,3\} ep; \citealp{lu2024take}), plus held-out \textbf{5-shot MMLU} \citep{hendrycks2020measuring} and \textbf{8-shot CoT GSM8K} \citep{cobbe2021training} post-merge.

\begin{figure*}[!t]
\begin{center}
\includegraphics[width=0.86\textwidth]{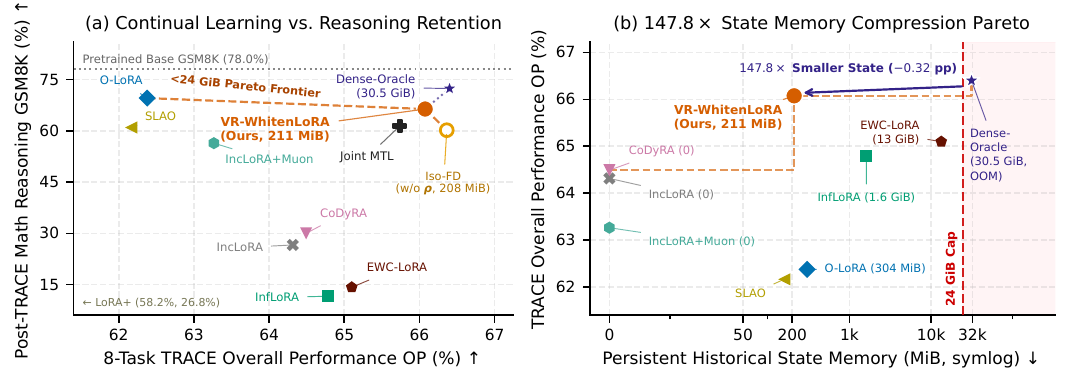}
\end{center}
\caption{Canonical \textbf{8-Task TRACE} on \texttt{Llama-3.1-8B-Instruct}. \textbf{(a)} \textbf{OP} vs.\ post-merge \textbf{GSM8K} $<\!24$\,GiB Pareto frontier: \textsc{VR-WhitenLoRA} ($211.2$\,MiB) lifts \textsc{Iso-FD} by $+6.20$\,pp \textbf{GSM8K}, closing $50.8\%$ of the gap to $30.5$\,GiB \textsc{Dense-Oracle}. \textbf{(b)} \textbf{OP} vs.\ persistent state (\texttt{symlog}), compressing $30.5$\,GiB \textsc{Dense-Whiten-Oracle} by $147.8\times$ ($-0.32$\,pp) under $24$\,GiB.}
\label{fig:e1_pareto}
\end{figure*}

\paragraph{Backbones and Deconfounded Baselines.}
We evaluate \texttt{Llama-3.1-8B-Instruct} \citep{grattafiori2024llama}, \texttt{Qwen2.5-3B-Instruct} \citep{qwen2024qwen2}, and \texttt{Llama-3.2-1B-Instruct} ($r=8, \alpha=16$, $7$ modules, batch $64$, static merge) against \textbf{Zero-Shot}, \textbf{\textsc{MTL}}, $30.5$\,GiB \textbf{\textsc{Dense-Whiten-Oracle}}, \textbf{\textsc{IncLoRA}}, \textbf{\textsc{LoRA+}} ($\eta_B=16\eta_A$; \citealp{hayou2024lora}), \textbf{\textsc{IncLoRA}+\texttt{Muon}} \citep{sincari2026muon}, \textbf{\textsc{SLAO}} \citep{qiao2025merge}, \textbf{\textsc{CoDyRA}} \citep{lu2024take}, and bug-fixed \textbf{\textsc{O-LoRA}} \citep{wang2023orthogonal}, \textbf{\textsc{InfLoRA}} \citep{liang2024inflora}, and \textbf{\textsc{EWC-LoRA}} \citep{zheng2026revisiting} (\cref{app:clean_audit}, \cref{tab:app_confound}). LRs are tuned once on $10\%$ Tasks~1--2 validation; \textsc{VR-WhitenLoRA} fixes $k=64, \beta_0=0.05$ (\cref{app:impl_details}). Metrics: $\mathbf{AA}/\mathbf{OP}\uparrow$, $\mathbf{BWT}\uparrow$ \citep{lopezpaz2017gradient}, $\mathbf{Fgt}\downarrow$, $\mathbf{LA}\uparrow$, $\|\Delta\mathbf{W}_t\|_F$, and $\mathrm{erank}_2(\Delta\mathbf{W}_t) = (\sum_i \sigma_i^2)^2 / \sum_i \sigma_i^4$.

\begin{table*}[!t]
\caption{Cross-architecture generalization on \texttt{Qwen2.5-3B-Instruct} and scale sweep to \texttt{Llama-3.2-1B-Instruct} ($k=64, \beta_0=0.05$; \cref{tab:app_orders_scale}; continual top-2: \textbf{bold}/\underline{underlined}). \textsc{VR-WhitenLoRA} reaches $\#1$ \textbf{BWT} and $72.20\%$ \textbf{GSM8K} on $3\text{B}$, and retains $61.9\%$ of base \textbf{GSM8K} ($21.80\%$ vs.\ $35.20\%$; $+3.2\text{--}3.6$\,pp over un-restored sketches) on $1\text{B}$.}
\label{tab:scale_family}
\vskip 0.06in
\begin{center}
\begin{small}
\setlength{\tabcolsep}{4.2pt}
\resizebox{\textwidth}{!}{%
\begin{tabular}{ll cc cc cc cc}
\toprule
 & & \multicolumn{2}{c}{\textbf{Standard CL (O1--O3)}} & \multicolumn{2}{c}{\textbf{15-Task (O4--O6)}} & \multicolumn{2}{c}{\textbf{8-Task TRACE}} & \multicolumn{2}{c}{\textbf{Post-TRACE Retention}} \\
\cmidrule(lr){3-4} \cmidrule(lr){5-6} \cmidrule(lr){7-8} \cmidrule(lr){9-10}
\textbf{Backbone} & \textbf{Method} & \textbf{AA}$\uparrow$ & \textbf{BWT}$\uparrow$ & \textbf{AA}$\uparrow$ & \textbf{BWT}$\uparrow$ & \textbf{OP}$\uparrow$ & \textbf{Fgt}$\downarrow$ & \textbf{MMLU}$\uparrow$ & \textbf{GSM8K}$\uparrow$ \\
\midrule
\texttt{Qwen2.5-3B} & Zero-Shot Pretrained
   & ---
   & ---
   & ---
   & ---
   & 23.96 
   & 0.00 
   & 63.10 
   & 72.40 
  \\
\texttt{Qwen2.5-3B} & \textsc{IncLoRA} + \texttt{AdamW}
   & 71.31$_{\pm 0.77}$ 
   & -3.85$_{\pm 0.78}$ 
   & \underline{77.45}$_{\pm 0.82}$ 
   & -2.08$_{\pm 0.82}$ 
   & 56.01 
   & 4.47 
   & 62.98 
   & 63.40 
  \\
\texttt{Qwen2.5-3B} & \textsc{IncLoRA} + \texttt{Muon}
   & 67.74$_{\pm 6.00}$ 
   & -5.23$_{\pm 3.95}$ 
   & ---
   & ---
   & 44.92 
   & 0.25 
   & \textbf{63.63} 
   & 71.00 
  \\
\texttt{Qwen2.5-3B} & \textsc{O-LoRA}
   & 70.77$_{\pm 0.96}$ 
   & -3.54$_{\pm 1.92}$ 
   & ---
   & ---
   & 55.66 
   & 2.43 
   & 63.22 
   & 65.80 
  \\
\texttt{Qwen2.5-3B} & \textsc{InfLoRA}
   & \textbf{73.26}$_{\pm 1.19}$ 
   & -0.85$_{\pm 0.69}$ 
   & \textbf{79.02}$_{\pm 0.58}$ 
   & -0.73$_{\pm 0.88}$ 
   & \underline{59.36} 
   & 1.09 
   & \underline{63.39} 
   & 62.60 
  \\
\texttt{Qwen2.5-3B} & \textsc{SLAO}
   & 71.29$_{\pm 0.81}$ 
   & -1.56$_{\pm 1.37}$ 
   & ---
   & ---
   & 55.46 
   & 2.83 
   & 63.04 
   & 65.00 
  \\
\texttt{Qwen2.5-3B} & \textsc{CoDyRA}
   & 71.39$_{\pm 0.87}$ 
   & -3.90$_{\pm 1.12}$ 
   & ---
   & ---
   & 55.74 
   & 5.18 
   & 62.87 
   & 63.20 
  \\
\texttt{Qwen2.5-3B} & \textsc{Hard-Null} ($\text{FD-}\mathbf{P}_\perp$)
   & 71.53$_{\pm 0.83}$ 
   & -0.62$_{\pm 0.34}$ 
   & 75.88$_{\pm 1.58}$ 
   & -0.63$_{\pm 0.98}$ 
   & \textbf{59.61} 
   & \textbf{0.11} 
   & 63.16 
   & 71.40 
  \\
\texttt{Qwen2.5-3B} & \textsc{Iso-FD} (w/o $\boldsymbol{\rho}_{<t}$)
   & 71.56$_{\pm 0.76}$ 
   & \underline{-0.58}$_{\pm 0.64}$ 
   & 75.90$_{\pm 1.54}$ 
   & \underline{-0.58}$_{\pm 0.74}$ 
   & 59.09 
   & \underline{0.22} 
   & 62.81 
   & \underline{72.00} 
  \\
\rowcolor{gray!12}
\texttt{Qwen2.5-3B} & \textbf{\textsc{VR-WhitenLoRA} (Ours)}
   & \underline{71.98}$_{\pm 1.13}$ 
   & \textbf{-0.07}$_{\pm 0.31}$ 
   & 76.10$_{\pm 1.37}$ 
   & \textbf{-0.47}$_{\pm 0.47}$ 
   & 58.68 
   & 0.41 
   & 62.98 
   & \textbf{72.20} 
  \\
\midrule
\texttt{Llama-3.2-1B} & Zero-Shot Pretrained
   & ---
   & ---
   & ---
   & ---
   & 21.52 
   & 0.00 
   & 44.97 
   & 35.20 
  \\
\texttt{Llama-3.2-1B} & \textsc{IncLoRA} + \texttt{AdamW}
   & ---
   & ---
   & 67.89$_{\pm 1.10}$ 
   & -2.31$_{\pm 0.19}$ 
   & 47.73 
   & 8.41 
   & \textbf{42.87} 
   & 14.20 
  \\
\texttt{Llama-3.2-1B} & \textsc{InfLoRA}
   & ---
   & ---
   & 66.75$_{\pm 0.46}$ 
   & -2.04$_{\pm 0.71}$ 
   & 44.58 
   & 2.83 
   & 26.32 
   & 4.40 
  \\
\texttt{Llama-3.2-1B} & \textsc{Hard-Null} ($\text{FD-}\mathbf{P}_\perp$)
   & ---
   & ---
   & \underline{68.27}$_{\pm 0.91}$ 
   & \textbf{+0.08}$_{\pm 0.62}$ 
   & \underline{55.76} 
   & \underline{0.24} 
   & 42.34 
   & \underline{18.60} 
  \\
\texttt{Llama-3.2-1B} & \textsc{Iso-FD} (w/o $\boldsymbol{\rho}_{<t}$)
   & ---
   & ---
   & \textbf{68.54}$_{\pm 0.76}$ 
   & \underline{+0.06}$_{\pm 0.80}$ 
   & \textbf{55.81} 
   & 0.40 
   & \underline{42.75} 
   & 18.20 
  \\
\rowcolor{gray!12}
\texttt{Llama-3.2-1B} & \textbf{\textsc{VR-WhitenLoRA} (Ours)}
   & ---
   & ---
   & \underline{68.27}$_{\pm 0.94}$ 
   & -0.21$_{\pm 1.14}$ 
   & 55.54 
   & \textbf{0.10} 
   & 41.99 
   & \textbf{21.80} 
  \\
\bottomrule
\end{tabular}%
}
\end{small}
\end{center}
\end{table*}

\subsection{Main Continual Learning and Retention Results}
\label{sec:main_results}

\paragraph{Continual Accuracy and Plasticity--Retention Profile.}
In \cref{tab:main_8b}, \textsc{VR-WhitenLoRA} leads all published continual baselines on \textbf{Standard CL} with
$77.82\%$ 
and
$+0.38\%$ 
\textbf{BWT}, winning \textbf{3/3} orders ($77.50\%, 77.86\%, 78.11\%$; \cref{tab:app_orders_8b}) within $0.84$\,pp of \textsc{MTL} ($78.66\%$). On homogeneous \textbf{15-Task} at $r=8$, damping trades $-1.89$\,pp plasticity (\textbf{LA} $80.18\%$ vs.\ $82.07\%$ \textsc{IncLoRA}) for $+0.43\%$ \textbf{BWT} ($80.58\%$ \textbf{AA}; reversing at $r=32$, \cref{sec:scaling_overhead}). On heterogeneous generative \textbf{TRACE}---spanning summarization, \texttt{Py150} Python code completion ($52.62\%$ retained vs.\ $20.39\%$ base, matching \textsc{MTL} at $52.61\%$), math, and simplification (\cref{tab:app_trace_tasks})---it maintains full plasticity (\textbf{LA} $66.51\%$ vs.\ $65.74\%$ \textsc{MTL}), reaching
$66.08\%$ 
\textbf{OP} and
$0.67\%$ 
\textbf{Fgt}---leading all $<\!24$\,GiB baselines and tracking $30.5$\,GiB \textsc{Dense-Whiten-Oracle} ($66.40\%$) within $0.32$\,pp at $147.8\times$ smaller state (\cref{fig:e1_pareto}b; \textsc{LoRA+} diverges, $\|\Delta\mathbf{W}_t\|_F > 33$).

\begin{table*}[!t]
\caption{Operator zoo, Robust FD (\textsc{RFD}) comparison, causal $\boldsymbol{\rho}_{<t}$ ablations, optimizer swaps, and sweeps on \texttt{Llama-3.1-8B}. Aligned $\boldsymbol{\rho}_{<t}$ beats isotropic \textsc{RFD}/\textsc{Iso-FD} ($+6.2\text{--}12.6$\,pp \textbf{GSM8K}), lifts \texttt{AdamW}/\texttt{Muon}, and is invariant to $\beta_0, c_{\mathrm{clip}}$, and init.}
\label{tab:ablation_opt}
\vskip 0.05in
\begin{center}
\begin{small}
\setlength{\tabcolsep}{3.7pt}
\resizebox{\textwidth}{!}{%
\begin{tabular}{l cc cc cc cc}
\toprule
 & \multicolumn{2}{c}{\textbf{15-Task Stream}} & \multicolumn{2}{c}{\textbf{8-Task TRACE}} & \multicolumn{2}{c}{\textbf{Post-TRACE Retention}} & \multicolumn{2}{c}{\textbf{TRACE Geometry}} \\
\cmidrule(lr){2-3} \cmidrule(lr){4-5} \cmidrule(lr){6-7} \cmidrule(lr){8-9}
\textbf{Operator Zoo / Surrogate $\widehat{\boldsymbol{\Sigma}}_{<t} = \mathbf{F}_{<t}^\top\mathbf{F}_{<t} + \mathbf{D}_{<t}$} & \textbf{AA}$\uparrow$ & \textbf{BWT}$\uparrow$ & \textbf{OP}$\uparrow$ & \textbf{BWT}$\uparrow$ & \textbf{MMLU}$\uparrow$ & \textbf{GSM8K}$\uparrow$ & $\|\Delta\mathbf{W}_t\|_F$ & $\mathrm{erank}_2(\Delta\mathbf{W}_t)$ \\
\midrule
\multicolumn{9}{l}{\emph{(a) Matched-\texttt{AdamW} spatial operator zoo, Robust FD (\textsc{RFD}) head-to-head, and causal $\boldsymbol{\rho}_{<t}$ interventions ($r=8, k=64$)}} \\
\bottomrule
\end{tabular}%
}
\end{small}
\end{center}
\end{table*}

\begin{figure*}[!t]
\begin{center}
\includegraphics[width=0.82\textwidth]{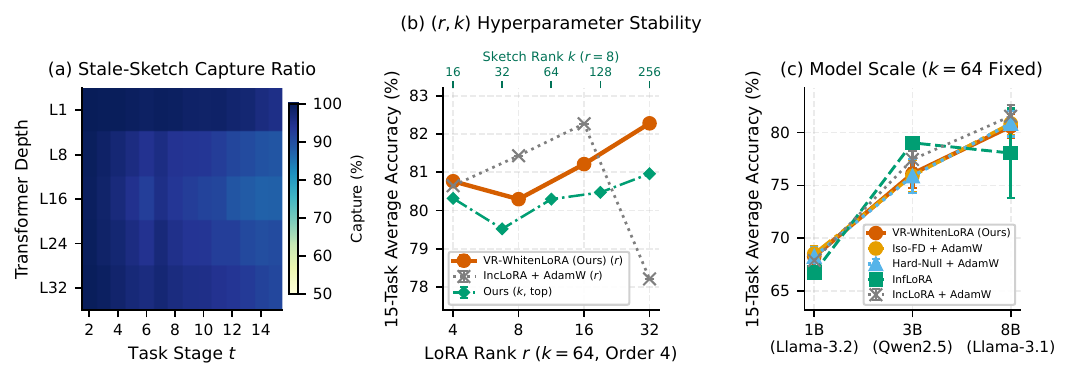}
\end{center}
\caption{Stale-sketch capture, capacity scaling, and model scale. \textbf{(a)} \textbf{Order~4} Task-1 capture $\frac{1}{r}\|\mathbf{Q}_{<t}^\top\mathbf{V}_{1,r}\|_F^2$ across $14$ merges on $8\text{B}$ (min $87.04\%$, mean $94.7\%$). \textbf{(b)} \textbf{Order~4} $k \in \{16..256\}$ and $r \in \{4..32\}$ ($+4.06$\,pp at $r=32$). \textbf{(c)} $1\text{B}\!\to\!8\text{B}$ scaling ($k=64$).}
\label{fig:e4_sensitivity}
\end{figure*}

\paragraph{Math Reasoning Retention Across 1B--8B Models.}
After eight \textbf{TRACE} tasks on $8\text{B}$, input-agnostic and frozen-$\mathbf{A}_t$ baselines collapse on \textbf{GSM8K} ($11.60\%$ \textsc{InfLoRA}, $14.20\%$ \textsc{EWC-LoRA}, $26.60\%$ \textsc{IncLoRA}, $30.00\%$ \textsc{CoDyRA}). On the $<\!24$\,GiB frontier (\cref{fig:e1_pareto}a), \textsc{VR-WhitenLoRA} pairs $66.08\%$ \textbf{TRACE OP} with
$66.40\%$ 
\textbf{GSM8K} ($+39.80$\,pp over \textsc{IncLoRA}, $+6.20$\,pp over \textsc{Iso-FD}, closing $50.8\%$ of the \textsc{Dense-Oracle} gap), while \textsc{O-LoRA} ($69.60\%$) loses $-3.70$\,pp \textbf{OP} ($62.38\%$). In \cref{tab:scale_family}, \textsc{VR-WhitenLoRA} scales steadily across $1\text{B}\to 8\text{B}$ (\cref{fig:e4_sensitivity}c), attaining $\#1$ \textbf{BWT} on $3\text{B}$ ($-0.07\%/-0.47\%$), near-pretrained $3\text{B}$ \textbf{GSM8K} at
$72.20\%$ 
(vs.\ $72.40\%$ base; $+8.80\text{--}9.60$\,pp over \textsc{IncLoRA}/\textsc{InfLoRA}), and $1\text{B}$ \textbf{GSM8K} at
$21.80\%$ 
(retaining $61.9\%$ of the
$35.20\%$ 
base; $+3.20\text{--}3.60$\,pp over un-restored sketches). On QKV-biased \texttt{Qwen2.5-3B} (unlike $1\text{B}$/$8\text{B}$ LLaMA), \textsc{InfLoRA} leads target accuracy at $-9.60$\,pp \textbf{GSM8K} cost ($62.60\%$), and $\boldsymbol{\rho}_{<t}$ adds $+0.20$\,pp over \textsc{Iso-FD} ($72.00\%$) despite $72.94\%$ uncaptured \texttt{down\_proj} variance (\cref{app:extra_results}): milder outlier fragility (\textsc{IncLoRA} drops $-9.0$\,pp vs.\ $-51.4$\,pp on $8\text{B}$) lets rank-$64$ principal whitening recover $95.6\%$ of the drop, leaving $0.40$\,pp headroom.

\begin{figure*}[!t]
\begin{center}
\includegraphics[width=0.86\textwidth]{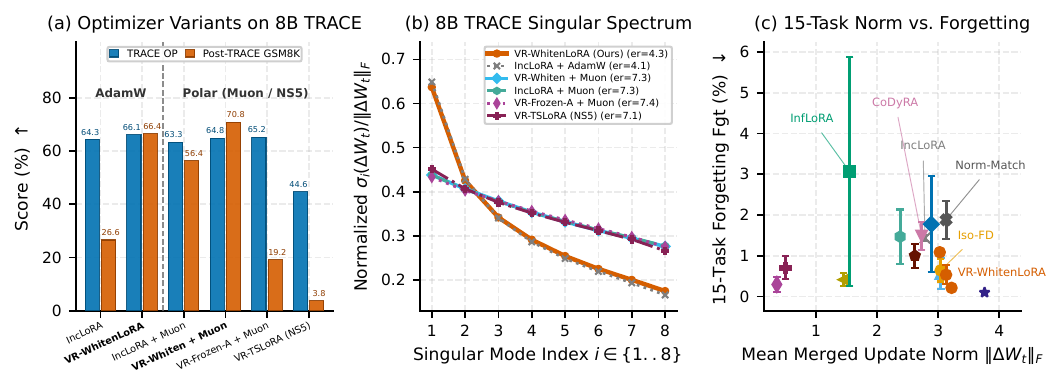}
\end{center}
\caption{Controlled optimizer swaps, \textbf{TRACE} spectra, and norm-deconfounding on \texttt{Llama-3.1-8B}. \textbf{(a)} \textbf{TRACE OP} \& \textbf{GSM8K}: right-whitening lifts both \texttt{AdamW} ($66.1\% / 66.4\%$) and \texttt{Muon} ($64.8\% / 70.8\%$), whereas frozen-$\mathbf{A}_t$ QR ($19.2\%$ \textbf{GSM8K}) and two-sided tangent \texttt{NS}$_5$ ($44.6\% / 3.8\%$) collapse. \textbf{(b)} \textbf{TRACE} spectra ($\mathrm{erank}_2 = 7.1\text{--}7.4$ vs.\ $4.1\text{--}4.3$). \textbf{(c)} \textbf{15-Task} $\|\Delta\mathbf{W}_t\|_F$ vs.\ forgetting.}
\label{fig:e3_spectral}
\end{figure*}

\subsection{Deconfounded Ablations and Spectral Geometry}
\label{sec:ablations}

\paragraph{Robust FD Comparison and Causal Dissection of $\boldsymbol{\rho}_{<t}$.}
In the operator zoo (\cref{tab:ablation_opt}a, \cref{fig:e2_mechanism}), un-restored FD operators score $+0.28$\,pp higher on \textbf{TRACE OP} ($66.36\%$ vs.\ $66.08\%$; \cref{tab:app_trace_tasks}) by leaving $(d_{\mathrm{in}}-k)$ tail coordinates unattenuated, yet fail to protect math reasoning: isotropic-ridge surrogates $\mathbf{F}_{<t}^\top\mathbf{F}_{<t} + \alpha\mathbf{I}$ drop \textbf{GSM8K} by $-6.20$\,pp at small ridge $\alpha\!=\!\gamma_0$ (\textsc{Iso-FD}, $60.20\%$, McNemar $p = 3.7\times 10^{-4}$; $1\text{B}$ $p < 0.02$), while imposing Robust FD's truncated-energy scalar floor $\alpha_{\mathrm{RFD}}\!=\!\frac{1}{2}\bar{\delta}_{<t}$ (\textsc{Adaptive RFD}; \citealp{luo2017online}) swamps per-channel outlier anisotropy and slashes \textbf{GSM8K} by $-12.60$\,pp to
$53.80\%$. 
Three causal interventions isolate why coordinate-aligned $\boldsymbol{\rho}_{<t}$ succeeds: (1) dropping rank-$k$ FD correlations (\textsc{Diagonal-Only}, $k\!=\!0$) collapses \textbf{GSM8K} by $-27.60$\,pp to
$38.80\%$ 
($p = 3.3\times 10^{-28}$); (2) permuting $\boldsymbol{\rho}_{<t}$ across coordinates (\textsc{Shuffled-$\boldsymbol{\rho}$}) preserves the exact $\mathbf{d}_{<t}$ distribution, $c_{\mathrm{ref}}$, and norm ($5.53$ vs.\ $5.61$) yet erases the gain at
$58.80\%$ 
($-7.60$\,pp, $p = 3.2\times 10^{-5}$; $p = 0.43$ vs.\ \textsc{Iso-FD}); and (3) restoring $\boldsymbol{\rho}_{<t}$ only on \texttt{down\_proj} (\textsc{Down-Only $\boldsymbol{\rho}$}) reaches
$66.39\%$ 
\textbf{OP} and
$63.80\%$ 
\textbf{GSM8K} ($+3.60$\,pp over \textsc{Iso-FD}, $p = 0.013$), recovering $58\%$ of the full gain from one stream.

\paragraph{Ruling Out Norm Shrinkage and Repository Confounds.}
Layerwise rescaling (\textsc{Norm-Matched IncLoRA}, $\|\Delta\mathbf{W}_t\|_F\!=\!5.61 / 3.13$; \cref{tab:ablation_opt}a, \cref{fig:e3_spectral}c) still suffers $3.5\times$ higher \textbf{15-Task} forgetting (%
$1.88\%$ 
vs.\
$0.54\%$) 
and $33.20\%$ \textbf{GSM8K}, ruling out step-size shrinkage \citep{lu2024take,liu2026when}. Stripping \textsc{O-LoRA}'s $\lambda_2$ penalty and $0.1\times$ LR drop adds $+5.58$\,pp \textbf{Std-CL AA} ($71.11\% \to 76.69\%$), and fixing \textsc{InfLoRA}'s $\sigma^4$ bug adds $+2.27$\,pp ($71.98\% \to 74.25\%$; \cref{tab:app_confound}), yet \textsc{VR-WhitenLoRA} ($77.82\%$) leads all clean baselines.

\paragraph{Optimizer Compatibility and One- vs.\ Two-Sided Whitening.}
In \cref{tab:ablation_opt}b and \cref{fig:e3_spectral}a,b, keeping one-sided right-whitening fixed while swapping \texttt{AdamW} for \texttt{Muon} (\textsc{VR-Whiten}+\texttt{Muon}) lifts \textbf{TRACE OP} from $63.27\%$ to
$64.79\%$ 
(\textbf{BWT} $-2.84\%\!\to\!+0.05\%$) and \textbf{GSM8K} from $56.40\%$ to
$70.80\%$ 
($+14.40$\,pp, $p = 6.1\times 10^{-10}$) despite a flat spectrum ($\mathrm{erank}_2 = 7.27$), showing right-whitening is optimizer-agnostic. Conversely, QR-frozen $\mathbf{A}_t$ strips $d_{<t,j}^{-1/2}$ coordinate damping (\textsc{VR-Frozen-}$\mathbf{A}$+\texttt{Muon}; \citealp{liu2026mlora},
$19.20\%$ 
\textbf{GSM8K}), while two-sided tangent whitening (\textsc{VR-TSLoRA}; \citealp{cesista2026lora}) distorts output coordinates across multi-epoch \textbf{TRACE} (%
$44.64\%$ 
\textbf{OP}, $3.80\%$ \textbf{GSM8K}), empirically confirming why one-sided right-whitening suffices for \cref{eq:output_drift}. Within right-whitening, \texttt{AdamW} leads on target plasticity ($+1.29$\,pp \textbf{OP}, $+1.76$\,pp \textbf{LA}, $+1.23$\,pp \textbf{MMLU}), whereas \texttt{Muon} trades plasticity for $+4.40$\,pp \textbf{GSM8K} ($p = 0.035$).

\begin{table}[!t]
\caption{Enforced $<\!24.0$\,GiB CUDA cap profile on \texttt{Llama-3.1-8B} (RTX 6000 Ada, \textbf{TRACE}, $\text{seq\_len}\!=\!1024$, $\text{micro\_bs}\!=\!2$, cached $\mathbf{A}_{\mathrm{eff},t}$; \cref{tab:app_wallclock}). All $128$ FP32 $64\!\times\!d_{\mathrm{in}}$ thin SVDs take $0.17$\,s ($41.9$\,GFLOPs) inside the $12.1$\,s pass.}
\label{tab:overhead_24g}
\vskip 0.05in
\begin{center}
\begin{small}
\setlength{\tabcolsep}{3.0pt}
\resizebox{\columnwidth}{!}{%
\begin{tabular}{l r r r r r}
\toprule
\textbf{Method} & \textbf{State} & \textbf{Peak} & \textbf{Step} & \textbf{Sketch} & \textbf{Infer} \\
 & \textbf{(MiB)} & \textbf{(GiB)} & \textbf{(ms)} & \textbf{(s)} & \textbf{(tok/s)} \\
\midrule
Dense Gram (\textsc{MLoRA})
   & 31232.0 
  & \textbf{OOM} & --- & --- & --- \\
\textsc{IncLoRA}
   & 0.0 
   & 15.53 
   & 8155.4 
   & 0.0 
   & 282.5 
  \\
\textsc{CoDyRA}
   & 0.0 
   & 15.53 
   & 8945.7 
   & 0.0 
   & 274.1 
  \\
\textsc{O-LoRA}
   & 304.0 
   & 15.58 
   & 8374.2 
   & 0.0 
   & 289.0 
  \\
\textsc{InfLoRA}
   & 1613.6 
   & 15.44 
   & 7695.1 
   & 137.4 
   & 289.3 
  \\
\rowcolor{gray!12}
\textbf{\textsc{VR-WhitenLoRA} (Ours)}
   & \textbf{211.2} 
   & 15.78 
   & 8147.2 
   & \textbf{12.1} 
   & 294.9 
  \\
\bottomrule
\end{tabular}%
}
\end{small}
\end{center}
\end{table}

\subsection{Sketch Validity, Clipping, Scaling, and Overhead}
\label{sec:scaling_overhead}

\paragraph{Stale-Sketch Capture, Clipping, and Overhead.}
Across $14$ merges on $8\text{B}$ (\textbf{Order~4}, probed L1--L32), sketches keep $\ge\!87.04\%$ Task-1 principal capture ($94.7\%$ mean; $87.20\%\text{--}94.99\%$ at $t\!=\!15$, \cref{fig:e4_sensitivity}a), with $384$ calibration examples capturing $99.95\%$ of top-$8$ energy ($1.54\%$ diagonal error; \cref{tab:app_surrogate_diag}). In \cref{tab:ablation_opt}c, \textbf{TRACE OP} and \textbf{GSM8K} stay flat across $\beta_0 \in [0.01, 0.20]$ ($65.86\%\text{--}66.08\%$ \textbf{OP}, $66.20\%\text{--}68.60\%$ \textbf{GSM8K}), \texttt{Kaiming} init ($65.60\%$ \textbf{OP}, $64.00\%$ \textbf{GSM8K}, $p = 0.17$), and the full clipping sweep $c_{\mathrm{clip}} \in \{1.5, 3.0, 5.0, \infty\}$ ($65.97\%\text{--}66.47\%$ \textbf{OP}, $66.40\%\text{--}67.80\%$ \textbf{GSM8K}, $p \ge 0.21$): notably, computing \emph{both} $\mathbf{F}_{<t}$ and $\boldsymbol{\rho}_{<t}$ from unclipped raw activations ($c_{\mathrm{clip}}\!\to\!\infty$) yields $65.99\%$ \textbf{OP} and $67.60\%$ \textbf{GSM8K}, ruling out clipping bias. On \textbf{15-Task} (\cref{fig:app_long15_traj,fig:app_heatmap}), $k\!=\!16$ ($55.2$\,MiB) reaches $80.32\%$ \textbf{AA} (\cref{tab:app_sweeps}b), and scaling to $r=32$ (\cref{fig:e4_sensitivity}b) reverses the $r=8$ plasticity gap: \textsc{IncLoRA} drops to
$78.22\%$, 
while \textsc{VR-WhitenLoRA} climbs to
$82.28\%$ 
($+4.06$\,pp, $\text{BWT}=+2.62\%$). Under a $24.0$\,GiB allocator cap (\cref{tab:overhead_24g}), dense Gram OOMs while cached \textsc{VR-WhitenLoRA} peaks at
$15.78$\,GiB 
($211.3$\,MiB cache), matches \textsc{IncLoRA} step time (%
$8147.2$\,ms 
vs.\
$8155.4$\,ms; 
$\le\!0.56\%$ at $\text{micro\_bs}\!\in\!\{4,8\}$), updates sketches in
$12.1$\,s 
($0.17$\,s SVDs; $+7.3\%\text{--}16.7\%$ wall time, $1.06\text{--}2.10\times$ faster than \textsc{InfLoRA}/\textsc{EWC-LoRA}, \cref{tab:app_wallclock}) at zero inference cost ($294.9$\,tok/s).

\section{Conclusion and Limitations}
\label{sec:conclusion}

We proposed \textsc{VR-WhitenLoRA} for rehearsal-free merged continual LoRA. Coupling four shared-stream FD sketches with aligned diagonal restoration ($211.2$\,MiB on $8\text{B}$) and cached $\mathcal{O}(r k d_{\mathrm{in}})$ right-whitening wins $3/3$ \textbf{Standard CL} orders over published baselines, pairs $<\!24$\,GiB Pareto-leading $8\text{B}$ \textbf{TRACE OP} ($66.08\%$) with $66.40\%$ \textbf{GSM8K} ($70.80\%$ \texttt{Muon}, $+6.2$\,pp over \textsc{Iso-FD}), and improves $1\text{B}\text{--}8\text{B}$ \textbf{GSM8K} retention at zero inference cost.

\paragraph{Limitations.}
(1) At $r=8$ on low-interference streams, fixed $\beta_0 = 0.05$ trades $\sim\!1\text{--}2$\,pp plasticity for retention before preventing $r=32$ collapse ($+4.06$\,pp); stream-adaptive damping and asymmetric $k$ ($k\!=\!64$ on \texttt{down\_proj}, smaller $k$ elsewhere) are natural extensions. (2) \cref{prop:isometry} gives exact isometry for $\widehat{\boldsymbol{\Sigma}}_{<t}$ (\cref{cor:surrogate_drift}, $\eta_{\mathrm{drift}}=0.86$), bounding layerwise quadratic drift rather than hard function-space invariance over long horizons. (3) Sketches update at task boundaries across \textbf{Standard CL}, \textbf{15-Task}, and \textbf{TRACE} (paired McNemar tests in \cref{sec:ablations}); a $\sim\!12$\,s $t\!=\!1$ anchor pass or online $\mathbf{v}_{<t}$ EMA can handle mid-task shifts.

\label{rf:body_end}

\section*{Impact Statement}
This paper advances parameter-efficient continual adaptation of large language models under single-GPU memory constraints without storing or replaying raw historical user data. Avoiding raw-data replay and preserving pretrained reasoning capabilities during sequential domain updates can lower both computational energy consumption and direct data-retention exposure in deployed language systems. However, retaining compressed second-moment activation sketches does not provide a formal privacy guarantee (such as differential privacy), and standard considerations regarding privacy auditing, responsible deployment, and evaluation of instruction-tuned language models still apply.

\bibliography{references}
\bibliographystyle{icml2026}

\newpage
\appendix
\onecolumn
\section{Proof of \cref{prop:isometry} and Unified Operator Specializations}
\label{app:proof_isometry}

\subsection{Proof of Exact Column-Covariance Isometry and Associative Equivalence}

Recall from \cref{sec:vr_whiten} that prior to task $t \ge 2$, each shared input stream holds normalized sketch rows $\mathbf{F}_{<t} = \frac{1}{\sqrt{t-1}}\mathbf{S}_{<t} \in \mathbb{R}^{k\times d_{\mathrm{in}}}$ and strictly positive damped residual diagonal entries $\mathbf{d}_{<t} = \boldsymbol{\rho}_{<t} + \gamma_0\mathbf{1} \in \mathbb{R}_{>0}^{d_{\mathrm{in}}}$, defining the variance-restored historical second-moment estimator
\begin{equation}
\widehat{\boldsymbol{\Sigma}}_{<t} = \mathbf{F}_{<t}^\top\mathbf{F}_{<t} + \operatorname{Diag}(\mathbf{d}_{<t}).
\end{equation}
Let $\mathbf{D}_{<t} = \operatorname{Diag}(\mathbf{d}_{<t})$. Factoring $\mathbf{D}_{<t}^{1/2}$ symmetrically from both sides yields
\begin{equation}
\label{eq:app_factored_sigma}
\widehat{\boldsymbol{\Sigma}}_{<t} = \mathbf{D}_{<t}^{1/2}\left(\mathbf{I}_{d_{\mathrm{in}}} + \widetilde{\mathbf{F}}_{<t}^\top\widetilde{\mathbf{F}}_{<t}\right)\mathbf{D}_{<t}^{1/2}, \qquad \widetilde{\mathbf{F}}_{<t} \coloneqq \mathbf{F}_{<t}\mathbf{D}_{<t}^{-1/2} \in \mathbb{R}^{k\times d_{\mathrm{in}}}.
\end{equation}
Let $\widetilde{\mathbf{F}}_{<t} = \widetilde{\mathbf{U}}_{<t}\operatorname{Diag}(\tilde{\mathbf{s}}_{<t})\widetilde{\mathbf{V}}_{<t}^\top$ be the thin singular value decomposition of $\widetilde{\mathbf{F}}_{<t}$, where $\widetilde{\mathbf{V}}_{<t} \in \mathbb{R}^{d_{\mathrm{in}}\times k}$ has orthonormal columns ($\widetilde{\mathbf{V}}_{<t}^\top\widetilde{\mathbf{V}}_{<t} = \mathbf{I}_k$) and $\tilde{\mathbf{s}}_{<t} = (\tilde{s}_{<t,1},\dots,\tilde{s}_{<t,k})^\top \ge \mathbf{0}$. Because $\mathbf{I}_{d_{\mathrm{in}}} + \widetilde{\mathbf{F}}_{<t}^\top\widetilde{\mathbf{F}}_{<t} = (\mathbf{I}_{d_{\mathrm{in}}} - \widetilde{\mathbf{V}}_{<t}\widetilde{\mathbf{V}}_{<t}^\top) + \widetilde{\mathbf{V}}_{<t}\operatorname{Diag}(\mathbf{1} + \tilde{\mathbf{s}}_{<t}^2)\widetilde{\mathbf{V}}_{<t}^\top$, its unique symmetric inverse square root is
\begin{align}
\left(\mathbf{I}_{d_{\mathrm{in}}} + \widetilde{\mathbf{F}}_{<t}^\top\widetilde{\mathbf{F}}_{<t}\right)^{-1/2}
&= \left(\mathbf{I}_{d_{\mathrm{in}}} - \widetilde{\mathbf{V}}_{<t}\widetilde{\mathbf{V}}_{<t}^\top\right) + \widetilde{\mathbf{V}}_{<t}\operatorname{Diag}\!\left((\mathbf{1} + \tilde{\mathbf{s}}_{<t}^2)^{-1/2}\right)\widetilde{\mathbf{V}}_{<t}^\top \nonumber\\
&= \mathbf{I}_{d_{\mathrm{in}}} - \widetilde{\mathbf{V}}_{<t}\operatorname{Diag}(\boldsymbol{\omega}_{<t})\widetilde{\mathbf{V}}_{<t}^\top,
\label{eq:app_inv_sqrt}
\end{align}
where $\omega_{<t,i} = 1 - (1 + \tilde{s}_{<t,i}^2)^{-1/2} \in [0, 1)$. By \cref{eq:right_whiten}, the induced linear right-whitening matrix $\mathbf{W}_{<t} = \operatorname{RightWhiten}_{<t}(\mathbf{I}_{d_{\mathrm{in}}})$ is the asymmetric factor
\begin{equation}
\label{eq:app_W_def}
\mathbf{W}_{<t} = \sqrt{c_{\mathrm{ref}}}\left(\mathbf{I}_{d_{\mathrm{in}}} - \widetilde{\mathbf{V}}_{<t}\operatorname{Diag}(\boldsymbol{\omega}_{<t})\widetilde{\mathbf{V}}_{<t}^\top\right)\mathbf{D}_{<t}^{-1/2}.
\end{equation}

\paragraph{Part 1 (Exact Column-Covariance Isometry).}
Substituting \cref{eq:app_factored_sigma,eq:app_inv_sqrt,eq:app_W_def} directly into $\mathbf{W}_{<t}\widehat{\boldsymbol{\Sigma}}_{<t}\mathbf{W}_{<t}^\top$ gives
\begin{align}
\mathbf{W}_{<t}\widehat{\boldsymbol{\Sigma}}_{<t}\mathbf{W}_{<t}^\top
&= c_{\mathrm{ref}}\left(\mathbf{I}_{d_{\mathrm{in}}} + \widetilde{\mathbf{F}}_{<t}^\top\widetilde{\mathbf{F}}_{<t}\right)^{-1/2} \mathbf{D}_{<t}^{-1/2}\left[\mathbf{D}_{<t}^{1/2}\left(\mathbf{I}_{d_{\mathrm{in}}} + \widetilde{\mathbf{F}}_{<t}^\top\widetilde{\mathbf{F}}_{<t}\right)\mathbf{D}_{<t}^{1/2}\right]\mathbf{D}_{<t}^{-1/2}\left(\mathbf{I}_{d_{\mathrm{in}}} + \widetilde{\mathbf{F}}_{<t}^\top\widetilde{\mathbf{F}}_{<t}\right)^{-1/2} \nonumber\\
&= c_{\mathrm{ref}}\,\mathbf{I}_{d_{\mathrm{in}}}.
\end{align}
Note carefully the non-commutativity order: placing $\mathbf{D}_{<t}^{-1/2}$ on the \emph{right} of $(\mathbf{I}_{d_{\mathrm{in}}} - \widetilde{\mathbf{V}}_{<t}\operatorname{Diag}(\boldsymbol{\omega}_{<t})\widetilde{\mathbf{V}}_{<t}^\top)$ cancels $\mathbf{D}_{<t}^{1/2}$ at the inner interface of $\mathbf{W}_{<t}\widehat{\boldsymbol{\Sigma}}_{<t}\mathbf{W}_{<t}^\top$ (numerical verification in FP64 achieves relative Frobenius error $<2\times 10^{-14}$). Consequently, for $\Delta\mathbf{W}_t = s\mathbf{B}_t\widetilde{\mathbf{A}}_t\mathbf{W}_{<t}$, the variance-restored quadratic drift satisfies
\begin{equation}
\operatorname{tr}\!\left(\Delta\mathbf{W}_t \widehat{\boldsymbol{\Sigma}}_{<t}\Delta\mathbf{W}_t^\top\right) = s^2 \operatorname{tr}\!\left(\mathbf{B}_t\widetilde{\mathbf{A}}_t \left(\mathbf{W}_{<t}\widehat{\boldsymbol{\Sigma}}_{<t}\mathbf{W}_{<t}^\top\right)\widetilde{\mathbf{A}}_t^\top\mathbf{B}_t^\top\right) = c_{\mathrm{ref}}\, s^2 \|\mathbf{B}_t\widetilde{\mathbf{A}}_t\|_F^2.
\end{equation}

\paragraph{Part 2 (Forward--Merge Associativity and Complexity).}
For any token activation batch $\mathbf{X} \in \mathbb{R}^{b_{\mathrm{tok}}\times d_{\mathrm{in}}}$ (row-wise convention), applying unconstrained LoRA to explicitly whitened activations $\widetilde{\mathbf{X}}_{\mathrm{whiten}} = \mathbf{X}\mathbf{W}_{<t}^\top$ computes
\begin{equation}
\Delta\mathbf{Y} = s\left((\mathbf{X}\mathbf{W}_{<t}^\top)\widetilde{\mathbf{A}}_t^\top\right)\mathbf{B}_t^\top = s\left(\mathbf{X}(\widetilde{\mathbf{A}}_t\mathbf{W}_{<t})^\top\right)\mathbf{B}_t^\top = s\left(\mathbf{X}\operatorname{RightWhiten}_{<t}(\widetilde{\mathbf{A}}_t)^\top\right)\mathbf{B}_t^\top.
\end{equation}
By linearity and the chain rule, both forward activations $\Delta\mathbf{Y}$ and parameter gradients $(\nabla_{\mathbf{B}_t}\mathcal{L}, \nabla_{\widetilde{\mathbf{A}}_t}\mathcal{L})$ are algebraically identical. Token-side whitening requires $\mathcal{O}(b_{\mathrm{tok}} k d_{\mathrm{in}})$ FLOPs per layer and must store intermediate whitened activations of shape $[b_{\mathrm{tok}}, d_{\mathrm{in}}]$ across all layers for backpropagation ($1.75$\,GiB for wide SwiGLU layers at $b_{\mathrm{tok}}=2048$). Weight-side folding evaluates $\operatorname{RightWhiten}_{<t}(\widetilde{\mathbf{A}}_t)$ on the small $[r, d_{\mathrm{in}}]$ factor in $4 r k d_{\mathrm{in}} + \mathcal{O}(r d_{\mathrm{in}}) = \mathcal{O}(r k d_{\mathrm{in}})$ FLOPs ($b_{\mathrm{tok}}/r = 256\times$ fewer whitening FLOPs at $b_{\mathrm{tok}}=2048, r=8$). Upon task completion, setting $\mathbf{W}_t \leftarrow \mathbf{W}_{t-1} + s\mathbf{B}_t\operatorname{RightWhiten}_{<t}(\widetilde{\mathbf{A}}_t)$ absorbs $\mathbf{W}_{<t}$ permanently into $\mathbf{W}_t$, yielding zero extra parameters, memory, or latency at inference. \qed

\begin{corollary}[True Historical Drift Bound and Realized Drift Ratio]
\label{cor:surrogate_drift}
Let $\boldsymbol{\Sigma}_{<t}$ denote the true uncentered historical second-moment matrix on the same activation distribution, and define the one-sided maximum relative whitening excess $\epsilon_+ \coloneqq \max\{0,\, \lambda_{\max}(\widehat{\boldsymbol{\Sigma}}_{<t}^{-1/2}(\boldsymbol{\Sigma}_{<t} - \widehat{\boldsymbol{\Sigma}}_{<t})\widehat{\boldsymbol{\Sigma}}_{<t}^{-1/2})\} \le \epsilon \coloneqq \|\widehat{\boldsymbol{\Sigma}}_{<t}^{-1/2}(\boldsymbol{\Sigma}_{<t} - \widehat{\boldsymbol{\Sigma}}_{<t})\widehat{\boldsymbol{\Sigma}}_{<t}^{-1/2}\|_2$. Then $\boldsymbol{\Sigma}_{<t} \preceq (1 + \epsilon_+)\widehat{\boldsymbol{\Sigma}}_{<t}$, and by \cref{prop:isometry}, the realized true-to-surrogate drift ratio $\eta_{\mathrm{drift}}(\Delta\mathbf{W}_t) \coloneqq \mathcal{I}_{<t}(\Delta\mathbf{W}_t) / \operatorname{tr}(\Delta\mathbf{W}_t \widehat{\boldsymbol{\Sigma}}_{<t}\Delta\mathbf{W}_t^\top)$ satisfies
\begin{equation}
\label{eq:app_true_drift_bound}
\mathcal{I}_{<t}(\Delta\mathbf{W}_t) = \eta_{\mathrm{drift}}(\Delta\mathbf{W}_t)\, c_{\mathrm{ref}}\, s^2 \|\mathbf{B}_t\widetilde{\mathbf{A}}_t\|_F^2 \le (1 + \epsilon_+)\, c_{\mathrm{ref}}\, s^2 \|\mathbf{B}_t\widetilde{\mathbf{A}}_t\|_F^2.
\end{equation}
\end{corollary}
\noindent\emph{Proof.} By definition of $\epsilon_+$, for every vector $\mathbf{u} \in \mathbb{R}^{d_{\mathrm{in}}}$, $\mathbf{u}^\top \widehat{\boldsymbol{\Sigma}}_{<t}^{-1/2}(\boldsymbol{\Sigma}_{<t}-\widehat{\boldsymbol{\Sigma}}_{<t})\widehat{\boldsymbol{\Sigma}}_{<t}^{-1/2}\mathbf{u} \le \epsilon_+ \|\mathbf{u}\|_2^2$. Substituting $\mathbf{u} = \widehat{\boldsymbol{\Sigma}}_{<t}^{1/2}\mathbf{z}$ yields $\mathbf{z}^\top\boldsymbol{\Sigma}_{<t}\mathbf{z} \le (1+\epsilon_+)\mathbf{z}^\top\widehat{\boldsymbol{\Sigma}}_{<t}\mathbf{z}$, hence $\boldsymbol{\Sigma}_{<t} \preceq (1+\epsilon_+)\widehat{\boldsymbol{\Sigma}}_{<t}$. Taking $\operatorname{tr}(\Delta\mathbf{W}_t (\cdot)\Delta\mathbf{W}_t^\top)$ and invoking \cref{prop:isometry} gives \cref{eq:app_true_drift_bound}. \qed

This separates three distinct claims and closes the loop empirically (\cref{tab:app_surrogate_diag}b,d): (i) exact column-covariance isometry holds for the variance-restored surrogate $\widehat{\boldsymbol{\Sigma}}_{<t}$; (ii) across all $d_{\mathrm{in}}=14{,}336$ directions, worst-case inverse-whitened $\epsilon_+$ is conservative ($20.3\text{--}4.06\times 10^3$ across streams at $t=8$) because $\gamma_0^{-1/2}$ amplifies near-zero variance coordinates, whereas unwhitened off-diagonal tail residuals $\mathbf{E}_{\mathrm{off}} \coloneqq (\boldsymbol{\Sigma}_{<t} - \mathbf{F}_{<t}^\top\mathbf{F}_{<t}) - \operatorname{Diag}(\operatorname{diag}(\boldsymbol{\Sigma}_{<t} - \mathbf{F}_{<t}^\top\mathbf{F}_{<t}))$ remain bounded at $\|\mathbf{E}_{\mathrm{off}}\|_2 / \|\boldsymbol{\Sigma}_{<t}\|_2 \in [0.0378, 0.0915]$ ($0.0715$ on final \texttt{down\_proj}; relative Frobenius error $\|\boldsymbol{\Sigma}_{<t}-\widehat{\boldsymbol{\Sigma}}_{<t}\|_F / \|\boldsymbol{\Sigma}_{<t}\|_F = 0.2294$ vs.\ $0.2612$ for \textsc{Iso-FD}), and on actual learned rank-$r$ updates $\Delta\mathbf{W}_t$ across \textbf{TRACE}, \textsc{VR-WhitenLoRA} realizes $\eta_{\mathrm{drift}}(\Delta\mathbf{W}_t) = 0.856 < 1$ ($0.857$ against unclipped $\boldsymbol{\Sigma}_{<t}$, vs.\ $34.948\times / 34.951\times$ surrogate underestimation for \textsc{Iso-FD}), cutting true unclipped \texttt{down\_proj} drift from $2.00$ (\textsc{IncLoRA}) and $0.52$ (\textsc{Iso-FD}) to $0.37$ ($-29\%$ vs.\ \textsc{Iso-FD}, $5.4\times$ below \textsc{IncLoRA}) and tracking the sketch-free ($\mathbf{E}_{\mathrm{off}}=\mathbf{0}$, matched $\gamma_0$ damping) \textsc{Dense-Whiten-Oracle} within $0.32$\,pp on \textbf{TRACE OP} (\cref{tab:main_8b}); and (iii) because $\mathbf{W}_{<t}$ is invertible for $\mathbf{d}_{<t} > \mathbf{0}$, downstream retention acts through continuous optimization geometry rather than restricting the rank-$r$ hypothesis class.

\begin{remark}[Coupling of \texttt{AdamW} Preconditioning with Residual Diagonal Scaling $\mathbf{D}_{<t}^{-1/2}$]
\label{rem:adamw_coupling}
On coordinates orthogonal to the rank-$k$ principal basis $\widetilde{\mathbf{V}}_{<t}$, \cref{eq:right_whiten} reduces to pure column scaling $\mathbf{A}_{\mathrm{eff},t,:,j} = \alpha_j \widetilde{\mathbf{A}}_{t,:,j}$ with $\alpha_j = \sqrt{c_{\mathrm{ref}} / d_{<t,j}}$. Under plain SGD, both the forward map and the backward gradient $\nabla_{\widetilde{\mathbf{A}}_{t,:,j}}\mathcal{L} = \alpha_j \nabla_{\mathbf{A}_{\mathrm{eff},t,:,j}}\mathcal{L}$ scale by $\alpha_j$, damping effective weight steps by $\alpha_j^2 = c_{\mathrm{ref}}/d_{<t,j}$. Under \texttt{AdamW}, coordinate-wise second-moment normalization $m_j / (\sqrt{v_j} + \epsilon)$ cancels $\alpha_j$ from the gradient ratio, so \texttt{AdamW} takes nearly uniform $\mathcal{O}(\eta)$ steps in $\widetilde{\mathbf{A}}_t$ space regardless of $d_{<t,j}$. Crucially, this does \emph{not} nullify variance-restored protection, for three reasons spanning finite-step and asymptotic regimes: (1) over typical continual task horizons ($14\text{--}42$ steps at $\eta=10^{-4}$), uniform $\mathcal{O}(\eta)$ steps in $\widetilde{\mathbf{A}}_t$ directly realize the isotropic parameter envelope assumed in \cref{prop:isometry}, while the forward reparameterization $\Delta\mathbf{A}_{\mathrm{eff},t,:,j} = \alpha_j \Delta\widetilde{\mathbf{A}}_{t,:,j}$ preserves exact first-order $d_{<t,j}^{-1/2}$ damping on merged weights; (2) at task start ($\mathbf{B}_t = \mathbf{0}$), multiplying QR-orthonormal $\widetilde{\mathbf{A}}_t^{(0)}$ by $\mathbf{W}_{<t}$ prevents high-variance outlier channels from dominating the initial gradient $\nabla_{\mathbf{B}_t}\mathcal{L}$; and (3) asymptotically over longer horizons (where short-horizon decay $(1-\eta\lambda)^{42}\approx 0.99996$ at $\lambda=0.01$ accumulates or larger $\lambda$ is used), decoupled weight decay $\tilde{a}_{s+1} = (1 - \eta\lambda)\tilde{a}_s - \eta u_s$ ($|u_s| = \mathcal{O}(1)$) enforces a horizon-independent steady-state bound $|\tilde{a}_s| \le \mathcal{O}(1/\lambda)$, keeping $\|\mathbf{A}_{\mathrm{eff},t,:,j}\|_2 \le \mathcal{O}(\alpha_j \sqrt{r}/\lambda) \propto d_{<t,j}^{-1/2}$.
\end{remark}

\subsection{Unified Operator Specializations for the 4-Rung Causal Ladder}

To eliminate initialization confounds, all trainable-$\mathbf{A}_t$ methods in our benchmark suite (all four rungs in \cref{tab:ablation_opt}a, the Table~1 trainable-$\mathbf{A}_t$ baselines, \textsc{Dense-Whiten-Oracle}, and Task~1 of \textsc{SLAO}) share identical QR-orthonormal initialization of $\widetilde{\mathbf{A}}_t$ ($\mathbf{B}_t = \mathbf{0}$) and execute the same forward/merge pipeline, while frozen-$\mathbf{A}_t$ methods (\textsc{InfLoRA}, \textsc{VR-Frozen-}$\mathbf{A}$) and \textsc{SLAO} tasks $t\ge 2$ follow their algorithm-specific bases. \textsc{Dense-Whiten-Oracle} uses the exact same dual-factor trainable $(\mathbf{B}_t, \widetilde{\mathbf{A}}_t)$ \texttt{AdamW} rule as \textsc{VR-WhitenLoRA}, replacing only the compressed sketch with full $30.5$\,GiB dense eigendecomposition ($\gamma_0 = 0.05\operatorname{median}(\operatorname{diag}(\boldsymbol{\Sigma}_{<t}))$, $c_{\mathrm{ref}} = \operatorname{median}(\lambda_i + \gamma_0)$). The four ladder rungs specialize \cref{eq:right_whiten} as follows:
\begin{itemize}[leftmargin=*, itemsep=2pt]
    \item \textbf{Rung 1 (\textsc{IncLoRA})}: $\operatorname{RightWhiten}_{<t}(\widetilde{\mathbf{A}}_t) = \widetilde{\mathbf{A}}_t$ ($0$\,MiB state).
    \item \textbf{Rung 2 (\textsc{Hard-Null}, $\text{FD-}\mathbf{P}_\perp$)}: Let $\mathbf{V}_k \in \mathbb{R}^{d_{\mathrm{in}}\times k}$ denote the right singular vectors of $\mathbf{F}_{<t}$. Setting $\widetilde{\mathbf{V}}_{<t} = \mathbf{V}_k$, $\boldsymbol{\omega}_{<t} = \mathbf{1}_k$, $\mathbf{d}_{<t} = \mathbf{1}_{d_{\mathrm{in}}}$, and $c_{\mathrm{ref}} = 1$ in \cref{eq:right_whiten} reduces exactly to $\widetilde{\mathbf{A}}_t(\mathbf{I}_{d_{\mathrm{in}}} - \mathbf{V}_k\mathbf{V}_k^\top)$.
    \item \textbf{Rung 3 (\textsc{Iso-FD})}: Setting $\boldsymbol{\rho}_{<t} = \mathbf{0}$ gives $\mathbf{d}_{<t} = \gamma_0\mathbf{1}_{d_{\mathrm{in}}}$ and $c_{\mathrm{ref}} = \gamma_0$, applying continuous inverse-square-root attenuation along $\mathbf{V}_k$ while leaving all $d_{\mathrm{in}}-k$ orthogonal directions at uniform gain $1$.
    \item \textbf{Rung 4 (\textsc{VR-WhitenLoRA})}: Restoring $\boldsymbol{\rho}_{<t} = [\bar{\mathbf{v}}_{<t} - \operatorname{diag}(\mathbf{F}_{<t}^\top\mathbf{F}_{<t})]_+$ across all four shared streams attenuates both the rank-$k$ principal subspace and high-variance SwiGLU outlier coordinates in the $(d_{\mathrm{in}}-k)$ tail.
    \item \textbf{Causal Interventions (\cref{tab:ablation_opt}a)}: \textsc{Diagonal-Only} ($k=0$) sets $\mathbf{F}_{<t} = \mathbf{0}$ and $\mathbf{d}_{<t} = \bar{\mathbf{v}}_{<t} + \gamma_0\mathbf{1}$ ($3.25$\,MiB state, no SVD); \textsc{Shuffled-$\boldsymbol{\rho}$} replaces $\boldsymbol{\rho}_{<t}$ with a coordinate-permuted $\pi(\boldsymbol{\rho}_{<t})$ (preserving the exact marginal distribution of $\mathbf{d}_{<t}$ and $c_{\mathrm{ref}}$ while breaking outlier alignment); and \textsc{Down-Only $\boldsymbol{\rho}$} restores $\boldsymbol{\rho}_{<t}$ exclusively on \texttt{down\_in} while keeping $\boldsymbol{\rho}_{<t}=\mathbf{0}$ (\textsc{Iso-FD}) on \texttt{attn\_in}, \texttt{o\_in}, and \texttt{mlp\_in}. Replacing QR initialization of $\widetilde{\mathbf{A}}_t$ with standard PEFT \texttt{Kaiming-Uniform} ($a=\sqrt{5}$) is also evaluated directly in \cref{tab:ablation_opt}c ($65.60\%$ \textbf{OP}, $64.00\%$ \textbf{GSM8K}, McNemar $p=0.17$), ruling out initialization confounds.
\end{itemize}

\section{Paradigm Taxonomy and Baseline Deconfounding Audit}
\label{app:clean_audit}

\begin{table*}[t]
\caption{Comparison of rehearsal-free, task-ID-free continual LoRA paradigms with zero-overhead static merging (\texttt{Llama-3.1-8B} persistent state sizes). \textbf{$T$-Invariant}: historical state and per-step cost stay $\mathcal{O}(1)$ as task count $T$ grows; \textbf{Input-Cov.\ Aware}: leverages historical activation second moments; \textbf{All-$d_{\mathrm{in}}$ Variance}: scales both top-$k$ principal directions and $(d_{\mathrm{in}}-k)$ residual coordinates; \textbf{Trainable $(\mathbf{B}_t,\mathbf{A}_t)$}: avoids freezing $\mathbf{A}_t$; \textbf{Momentum-Consistent}: differentiable forward parameterization without post-step parameter overwrites ($\checkmark$: satisfied; $\triangle$: partial; $\times$: not satisfied). $^\ddagger$\textsc{SPACE-LoRA} stores dense input Gram and input-Fisher matrices ($H_m^{<t}, F_{m,\mathrm{past}}^{(t)} \in \mathbb{R}^{d_{\mathrm{in}}\times d_{\mathrm{in}}}$) per adapted module.}
\label{tab:taxonomy}
\vskip 0.06in
\begin{center}
\begin{small}
\setlength{\tabcolsep}{4.6pt}
\resizebox{\textwidth}{!}{%
\begin{tabular}{l l c c c c c}
\toprule
\textbf{Continual LoRA Paradigm (Representative Methods)} & \textbf{Historical State ($8\text{B}$)} & \textbf{$T$-Invariant} & \textbf{Input-Cov.\ Aware} & \textbf{All-$d_{\mathrm{in}}$ Variance} & \textbf{Trainable $(\mathbf{B}_t,\mathbf{A}_t)$} & \textbf{Momentum-Consistent} \\
\midrule
Input-Agnostic Merging (\textsc{SLAO}, \textsc{ChainLoRA}, \textsc{CoDyRA}; \citealp{qiao2025merge,yin2026chainlora,lu2024take})
  & $\mathcal{O}(1)$ ($0\text{--}160$\,MiB) & $\checkmark$ & $\times$ & $\times$ & $\checkmark$ & $\checkmark$ \\
Expanding Pool / Shared Basis (\textsc{O-LoRA}, \textsc{SD-LoRA}, \textsc{Share}; \citealp{wang2023orthogonal,wu2025lora,kaushik2026shared})
  & $\mathcal{O}(T r d_{\mathrm{in}})$ ($304\!\to\!570$\,MiB) & $\times$ & $\times$ & $\times$ & $\checkmark$ & $\checkmark$ \\
Weight-Space Regularization (\textsc{EWC-LoRA}, \textsc{LaLoRA}; \citealp{zheng2026revisiting,sliwa2025mitigating})
  & $\mathcal{O}(d_{\mathrm{out}} d_{\mathrm{in}})$ ($13.0$\,GiB) & $\checkmark$ & $\times$ & $\triangle$ & $\checkmark$ & $\checkmark$ \\
Growing Nullspace Projection (\textsc{InfLoRA}; \citealp{liang2024inflora})
  & $\mathcal{O}(k_{\le T} d_{\mathrm{in}})$ ($1.6$\,GiB) & $\times$ & $\checkmark$ & $\times$ & $\times$ & $\checkmark$ \\
Task-Aware Frozen Core (\textsc{FCCA}, \textsc{TLoRA}; \citealp{ye2026frozen,lin2026tlora})
  & $\mathcal{O}(d_{\mathrm{in}}^2)$ ($30.5$\,GiB, single-task) & $\checkmark$ & $\checkmark$ & $\times$ & $\times$ & $\checkmark$ \\
Post-Step Hard Projection (\textsc{SPACE-LoRA}, \textsc{WRP}; \citealp{yoo2026space,wang2026bilinear})
  & $\mathcal{O}(d_{\mathrm{in}}^2)$ ($>\!60$\,GiB, OOM)$^\ddagger$ & $\checkmark$ & $\checkmark$ & $\times$ & $\checkmark$ & $\times$ \\
Dense Gram Whitening (\textsc{MLoRA}/\textsc{MuLoRA}, \textsc{BISECT}; \citealp{liu2026mlora,saliencro2026bisect})
  & $\mathcal{O}(d_{\mathrm{in}}^2)$ ($30.5$\,GiB, OOM) & $\checkmark$ & $\checkmark$ & $\checkmark$ & $\times$ & $\triangle$ \\
\rowcolor{gray!12}
\textbf{\textsc{VR-WhitenLoRA} (Ours)}
  & $\mathcal{O}(k d_{\mathrm{in}})$ (\textbf{211.2\,MiB}) & $\checkmark$ & $\checkmark$ & $\checkmark$ & $\checkmark$ & $\checkmark$ \\
\bottomrule
\end{tabular}%
}
\end{small}
\end{center}
\end{table*}

\begin{table}[t]
\caption{Baseline repository confound isolation on \texttt{Llama-3.1-8B-Instruct} (\textbf{Standard CL}, \textbf{Orders 1--3} mean$_{\pm\text{SD}}$). Removing \textsc{O-LoRA}'s undocumented $\lambda_2$ norm penalty and $0.1\times$ LR drop adds $+5.58$\,pp \textbf{AA}, and fixing \textsc{InfLoRA}'s $\sigma^4$ DualGPM energy bug adds $+2.27$\,pp \textbf{AA}, yet \textsc{VR-WhitenLoRA} leads all deconfounded baselines without shrinking $\|\Delta\mathbf{W}_t\|_F$.}
\label{tab:app_confound}
\vskip 0.05in
\begin{center}
\begin{small}
\setlength{\tabcolsep}{4.8pt}
\begin{tabular}{l c c c c}
\toprule
\textbf{Implementation} & \textbf{AA}$\uparrow$ & \textbf{LA}$\uparrow$ & \textbf{BWT}$\uparrow$ & $\|\Delta\mathbf{W}_t\|_F$ \\
\midrule
\textsc{O-LoRA} (Orig.\ $\lambda_2$, $0.1\times$ LR)
   & 71.11$_{\pm 2.23}$ 
   & 71.09 
   & +0.02 
   & 0.86 
  \\
\textsc{O-LoRA} (Clean protocol)
   & 76.69$_{\pm 0.28}$ 
   & 76.64 
   & +0.07 
   & 3.57 
  \\
\textsc{InfLoRA} (Orig.\ $\sigma^4$ bug)
   & 71.98$_{\pm 1.85}$ 
   & 72.76 
   & -1.05 
   & 1.70 
  \\
\textsc{InfLoRA} (Clean trace)
   & 74.25$_{\pm 2.52}$ 
   & 74.23 
   & +0.02 
   & 1.70 
  \\
\rowcolor{gray!12}
\textbf{\textsc{VR-WhitenLoRA} (Ours)}
   & \textbf{77.82}$_{\pm 0.30}$ 
   & \textbf{77.54} 
   & \textbf{+0.38} 
   & 3.89 
  \\
\bottomrule
\end{tabular}
\end{small}
\end{center}
\end{table}

\Cref{tab:taxonomy} summarizes how \textsc{VR-WhitenLoRA} compares against existing rehearsal-free continual LoRA families across historical state complexity, $T$-invariance, full-coordinate variance coverage, dual-factor trainability, and optimizer momentum consistency. During code-level reproduction of prior continual LoRA repositories, we also identified three implementation-level confounds that substantially distort raw baseline comparisons (\cref{tab:app_confound}):
\begin{enumerate}[leftmargin=*, itemsep=3pt]
    \item \textbf{\textsc{O-LoRA} \citep{wang2023orthogonal}}: Beyond the subspace orthogonality loss $\lambda_1 \sum_{i<t}\|\mathbf{A}_i\mathbf{A}_t^\top\|_1$, the official training script applies an undocumented Frobenius-norm penalty $\lambda_2(\|\mathbf{A}_t\|_F + \|\mathbf{B}_t\|_F)$ and reduces the LLaMA learning rate by $10\times$ ($10^{-3} \to 10^{-4}$) starting from Task 2, shrinking merged task updates by $4.15\times$ ($\|\Delta\mathbf{W}_t\|_F = 0.86$ vs.\ $3.57$). Removing $\lambda_2$ and maintaining a consistent cross-task learning rate raises \textbf{Standard CL AA} on \texttt{Llama-3.1-8B} from $71.11\%$ to $76.69\%$ ($+5.58$\,pp).
    \item \textbf{\textsc{InfLoRA} \citep{liang2024inflora}}: When selecting DualGPM principal components from the second-moment Gram matrix $\mathbf{C}_\tau = \frac{1}{N_\tau}\mathbf{X}_\tau^\top\mathbf{X}_\tau$ (whose eigenvalues $\lambda_i(\mathbf{C}_\tau) = \sigma_i(\mathbf{X}_\tau)^2 / N_\tau$ are already squared singular values), the official implementation squares the eigenvalues a second time (\texttt{(S**2).sum()}), thresholding fourth-power Frobenius energy $\sum_i \sigma_i^4$ rather than variance trace $\sum_i \sigma_i^2$. Restoring exact trace-energy thresholding improves \textbf{Standard CL AA} from $71.98\%$ to $74.25\%$ ($+2.27$\,pp).
    \item \textbf{\textsc{EWC-LoRA} \citep{zheng2026revisiting}}: An official vision implementation accumulated factors via $\mathbf{A}_{\mathrm{cum}} \mathrel{+}= \mathbf{A}_t, \mathbf{B}_{\mathrm{cum}} \mathrel{+}= \mathbf{B}_t$, introducing untrained cross-terms $\mathbf{B}_{\mathrm{cum}}\mathbf{A}_t + \mathbf{B}_t\mathbf{A}_{\mathrm{cum}}$. Our clean LLM implementation merges exact task products $\mathbf{W}_t \leftarrow \mathbf{W}_{t-1} + s\mathbf{B}_t\mathbf{A}_t$ and evaluates Proposition~3 of \citet{zheng2026revisiting} in closed form layer-by-layer ($\nabla_{\mathbf{B}_t}\mathcal{R} = \lambda s (\mathbf{F}_W \odot s\mathbf{B}_t\mathbf{A}_t)\mathbf{A}_t^\top$, $\nabla_{\mathbf{A}_t}\mathcal{R} = \lambda s \mathbf{B}_t^\top(\mathbf{F}_W \odot s\mathbf{B}_t\mathbf{A}_t)$) without materializing a $26$\,GiB second-order autograd graph.
\end{enumerate}

\section{Benchmark Permutations and Implementation Details}
\label{app:impl_details}

\paragraph{Task Orders.}
We follow the exact task permutations of \citet{wang2023orthogonal} and \citet{razdaibiedina2023progressive}:
\begin{itemize}[leftmargin=*, itemsep=2pt]
    \item \textbf{Order 1}: \texttt{dbpedia} $\to$ \texttt{amazon} $\to$ \texttt{yahoo} $\to$ \texttt{agnews}.
    \item \textbf{Order 2}: \texttt{dbpedia} $\to$ \texttt{amazon} $\to$ \texttt{agnews} $\to$ \texttt{yahoo}.
    \item \textbf{Order 3}: \texttt{yahoo} $\to$ \texttt{amazon} $\to$ \texttt{agnews} $\to$ \texttt{dbpedia}.
    \item \textbf{Order 4}: \texttt{mnli} $\to$ \texttt{cb} $\to$ \texttt{wic} $\to$ \texttt{copa} $\to$ \texttt{qqp} $\to$ \texttt{boolqa} $\to$ \texttt{rte} $\to$ \texttt{imdb} $\to$ \texttt{yelp} $\to$ \texttt{amazon} $\to$ \texttt{sst2} $\to$ \texttt{dbpedia} $\to$ \texttt{agnews} $\to$ \texttt{multirc} $\to$ \texttt{yahoo}.
    \item \textbf{Order 5}: \texttt{multirc} $\to$ \texttt{boolqa} $\to$ \texttt{wic} $\to$ \texttt{mnli} $\to$ \texttt{cb} $\to$ \texttt{copa} $\to$ \texttt{qqp} $\to$ \texttt{rte} $\to$ \texttt{imdb} $\to$ \texttt{sst2} $\to$ \texttt{dbpedia} $\to$ \texttt{agnews} $\to$ \texttt{yelp} $\to$ \texttt{amazon} $\to$ \texttt{yahoo}.
    \item \textbf{Order 6}: \texttt{yelp} $\to$ \texttt{amazon} $\to$ \texttt{mnli} $\to$ \texttt{cb} $\to$ \texttt{copa} $\to$ \texttt{qqp} $\to$ \texttt{rte} $\to$ \texttt{imdb} $\to$ \texttt{sst2} $\to$ \texttt{dbpedia} $\to$ \texttt{agnews} $\to$ \texttt{yahoo} $\to$ \texttt{multirc} $\to$ \texttt{boolqa} $\to$ \texttt{wic}.
    \item \textbf{TRACE Canonical Stream} \citep{wang2023trace}: \texttt{C-STANCE} ($2$\,ep) $\to$ \texttt{FOMC} ($1$\,ep) $\to$ \texttt{MeetingBank} ($3$\,ep) $\to$ \texttt{Py150} ($2$\,ep) $\to$ \texttt{ScienceQA} ($1$\,ep) $\to$ \texttt{NumGLUE-cm} ($2$\,ep) $\to$ \texttt{NumGLUE-ds} ($2$\,ep) $\to$ \texttt{20Minuten} ($3$\,ep).
\end{itemize}

\paragraph{Evaluation Metrics, TRACE Scoring, and Sample Budgets.}
Let $R_{t,j} \in [0, 100]$ denote the test score on task $\mathcal{T}_j$ evaluated after merging task $\mathcal{T}_t$ ($1 \le j \le t \le T$). Final average accuracy (or overall performance on \textbf{TRACE}) is $\text{AA}/\text{OP} = \frac{1}{T}\sum_{j=1}^T R_{T,j}$, learning plasticity is $\text{LA} = \frac{1}{T}\sum_{j=1}^T R_{j,j}$, backward transfer is $\text{BWT} = \frac{1}{T-1}\sum_{j=1}^{T-1}(R_{T,j} - R_{j,j})$ \citep{lopezpaz2017gradient}, and average forgetting is $\text{Fgt} = \frac{1}{T-1}\sum_{j=1}^{T-1}\max_{1 \le t < T}(R_{t,j} - R_{T,j})$. Global task update norm is $\|\Delta\mathbf{W}_t\|_F = (\sum_{\ell=1}^L \sum_{m=1}^7 \|\Delta\mathbf{W}_t^{(\ell,m)}\|_F^2)^{1/2}$ averaged over $t = 1,\dots,T$, and stale-sketch Task-1 principal-subspace capture (\cref{fig:e4_sensitivity}a) at stage $t \ge 2$ is $\frac{1}{r}\|\mathbf{Q}_{<t}^\top \mathbf{V}_{\mathcal{T}_1, r}^{(t)}\|_F^2$ across probed layers $\ell \in \{1, 8, 16, 24, 32\}$, where $\mathbf{Q}_{<t} \in \mathbb{R}^{d_{\mathrm{in}}\times k}$ is the orthonormal row basis of $\mathbf{S}_{<t}$ and $\mathbf{V}_{\mathcal{T}_1,r}^{(t)} \in \mathbb{R}^{d_{\mathrm{in}}\times r}$ holds the top-$r$ right singular vectors of Task-1 activations under merged backbone $\mathbf{W}_t$. Each task uses up to $1{,}000$ training examples ($90\%$ train / $10\%$ stratified validation; smaller SuperGLUE tasks such as \texttt{cb}, \texttt{copa}, and \texttt{rte} use their full official training splits). Official \textbf{TRACE} task metrics (all scaled to $[0,100]$) are exact-match accuracy for \texttt{C-STANCE}, \texttt{FOMC}, and \texttt{ScienceQA} ($\le 16$ new tokens), \texttt{ROUGE-L} F1 for \texttt{MeetingBank} ($\le 256$ tokens), first-line fuzzy code similarity for \texttt{Py150} ($\le 64$ tokens), numeric-match accuracy for \texttt{NumGLUE-cm}/\texttt{NumGLUE-ds} ($\le 32$ tokens), and sentence-level \texttt{SARI} for \texttt{20Minuten} ($\le 192$ tokens), all decoded greedily (\texttt{do\_sample=False}). Evaluation caps use up to $500$ test examples per task ($250$ for long-generation \texttt{MeetingBank} and \texttt{20Minuten}). Post-merge general retention evaluates $1{,}710$ \textbf{5-shot MMLU} items ($30/\text{subject} \times 57$) via single-forward next-token log-likelihood argmax over \{\texttt{" A"}, \texttt{" B"}, \texttt{" C"}, \texttt{" D"}\}, $456$ \textbf{MMLU-mini} trajectory items ($8/\text{subject} \times 57$), and $500$ \textbf{8-shot CoT GSM8K} problems ($\text{max\_source\_len}=1024$, standard $8$-shot Chain-of-Thought exemplars) under deterministic single-path greedy decoding (\texttt{pass@1}, \texttt{do\_sample=False}, $\text{temperature}=0$, no nucleus/top-$k$ sampling or self-consistency) with $\text{max\_new\_tokens}=256$, early stopping on \texttt{"\textbackslash nQuestion:"} / \texttt{"\textbackslash n\textbackslash nQ:"} or completed \texttt{"\#\#\#\#"} answer lines, and exact numeric matching on the number parsed after \texttt{"\#\#\#\#"} (falling back to the final numeric token if \texttt{"\#\#\#\#"} is omitted).

\paragraph{Streaming Sketching, Per-Step Leaf Caching, and Memory Accounting.}
At the end of each task $\tau$, the no-grad sketch pass subsamples up to $384$ training examples (at the convergence knee capturing $99.95\%$ of top-$8$ subspace energy and $1.54\%$ relative diagonal error vs.\ $N_{\mathrm{cal}}=900$; \cref{tab:app_surrogate_diag}c) and skips the vocabulary \texttt{lm\_head}. To keep estimation strictly single-pass, each stream buffers the first $\ge 1{,}024$ valid tokens to compute the task norm median $m_\tau$, retroactively clips and ingests those buffered tokens via \cref{eq:soft_clip}, and applies the same $m_\tau$ to all remaining tokens in the pass. Within those examples, the coordinate second-moment vector $\mathbf{v}_\tau$ accumulates \emph{all} valid clipped tokens (normalized by $N_{\mathrm{full}}$), whereas the FD sketch $\mathbf{S}_\tau$ subsamples up to $160$ valid tokens per batch (normalized by $\sqrt{N_{\mathrm{sub}}}$), flushing accumulated chunks whenever the buffer reaches $2{,}048$ rows via thin SVD and merging the $2k$-row concatenation $[\mathbf{S}_{<\tau}; \mathbf{S}_\tau]$ back to rank $k$ at task end; finite-sample discrepancy between $N_{\mathrm{full}}$ and $N_{\mathrm{sub}}$ also motivates the non-negative clamp $[\cdot]_+$ in \cref{eq:diag_restore}, yielding $\operatorname{diag}(\widehat{\boldsymbol{\Sigma}}_{<t}) = \max(\bar{\mathbf{v}}_{<t}, \operatorname{diag}(\mathbf{F}_{<t}^\top\mathbf{F}_{<t})) + \gamma_0\mathbf{1} \ge \bar{\mathbf{v}}_{<t} + \gamma_0\mathbf{1}$. Across all $128$ shared streams on \texttt{Llama-3.1-8B} ($k=64$), constructing the cached whitening operators via thin SVD requires $41.93$\,GFLOPs and executes in $167.3$\,ms total ($1.38\%$ of the $12.1$\,s fused $\text{batch}=8, \text{max\_src}=896$ boundary pass in \cref{tab:overhead_24g}; across full training streams in \cref{tab:app_wallclock}, boundary passes average $12.6\text{--}15.6$\,s/task on \textbf{Standard CL}/\textbf{15-Task} and $22.8$\,s/task on $\text{seq\_len}=1024$ \textbf{TRACE}, accounting for the $+7.3\%\text{--}16.7\%$ end-to-end wall-clock difference over \textsc{IncLoRA}, whereas \cref{tab:app_surrogate_diag}c's $27.18$\,s reflects a standalone $128$-hook diagnostic pass padded at $\text{batch}=16$). During gradient-accumulated or activation-checkpointed training, $\widetilde{\mathbf{A}}_t$ is invariant across micro-batches within one optimizer step: evaluating $\mathbf{A}_{\mathrm{eff},t} = \operatorname{RightWhiten}_{<t}(\widetilde{\mathbf{A}}_t)$ once per step as a detached leaf tensor and backpropagating accumulated $\nabla_{\mathbf{A}_{\mathrm{eff},t}}\mathcal{L}$ once prior to \texttt{opt.step()} preserves exact FP32 gradients (verified to $<5\times 10^{-7}$ max difference) while eliminating redundant micro-batch matmuls (\cref{tab:overhead_24g}). On \texttt{Llama-3.1-8B} ($L=32$ blocks, $k=64$), the four shared streams have input widths $d_{\mathrm{in}} \in \{4{,}096\ (\texttt{attn\_in}), 4{,}096\ (\texttt{o\_in}), 4{,}096\ (\texttt{mlp\_in}), 14{,}336\ (\texttt{down\_in})\}$ ($\sum_{s=1}^4 d_{\mathrm{in}}^{(s)} = 26{,}624$), so FP32 ($4$\,B) persistent storage of $(\mathbf{S}_{<t}, \mathbf{v}_{<t})$ is $32 \times 65 \times 26{,}624 \times 4\text{\,B} = 211.25$\,MiB ($113.75$\,MiB for \texttt{down\_in} and $32.50$\,MiB for each $4{,}096$-wide stream); live within-task cached whitening operators $(\widetilde{\mathbf{V}}_{<t}, \boldsymbol{\omega}_{<t}, \mathbf{d}_{<t}^{-1/2})$ occupy $211.28$\,MiB, and temporary $64\times 64$ Gram thin-SVD workspace at task boundaries is $<25$\,MiB, all accounted for inside the $15.78$\,GiB training peak VRAM under the $24.0$\,GiB cap in \cref{tab:overhead_24g}.

\paragraph{Hyperparameter Summary.}
All experiments run in \texttt{BF16} precision (with \texttt{FP32} LoRA parameters and \texttt{FP32} sketches) on an NVIDIA RTX 6000 Ada ($48$\,GB; enforced $24.0$\,GiB CUDA allocator cap for \cref{tab:overhead_24g}). Each dataset's training split is partitioned into $90\%$ train and $10\%$ stratified IID validation with test splits strictly isolated (for reproducibility, data partitioning/subsampling and adapter initialization use deterministic seeds $2026$ and $42$). Across all methods, effective batch size is $64$, weight decay is $0.01$, maximum sequence length is $512$ on \textbf{Standard CL}/\textbf{15-Task} and $1024$ on \textbf{TRACE}, and cross-entropy loss is normalized by total valid supervised tokens per effective batch so gradient accumulation is invariant to micro-batch size. Standard \texttt{AdamW} continual LoRA methods share a calibrated base learning rate ($10^{-4}$ on \texttt{Llama-3.1-8B} from $\{10^{-4}, 2\times 10^{-4}, 5\times 10^{-4}\}$; calibrated once from $\{10^{-4}, 2\times 10^{-4}\}$ on Tasks 1--2 IID validation for $3\text{B}/1\text{B}$), while heterogeneous optimizer families (\textsc{LoRA+} $\eta_B=16\eta_A$ in $\{5\times 10^{-5}, 10^{-4}, 2\times 10^{-4}\}$ and \texttt{Muon}/\texttt{NS}$_5$ variants in $\{5\times 10^{-4}, 10^{-3}, 3\times 10^{-3}\}$) calibrate once on the same Tasks 1--2 IID validation split. For \textsc{LoRA+}, validation selects $\eta_A = 10^{-4}$ on \textbf{Standard CL}/\textbf{15-Task} and the lowest grid point $\eta_A = 5\times 10^{-5}$ ($\eta_B = 8\times 10^{-4}$) on \textbf{TRACE}; even at the grid lower bound $\eta_A = 5\times 10^{-5}$, $16\times$ $\mathbf{B}_t$ step amplification compounds across sequential merges to $\|\Delta\mathbf{W}_t\|_F = 33.35$ on \textbf{TRACE} ($44.79\text{--}48.18$ on \textbf{15-Task}/\textbf{Standard CL}), inducing sequential overwrite drift within the shared LR grid. Method constants follow official defaults: \textsc{O-LoRA} $\lambda_1 = 0.5$, \textsc{EWC-LoRA} $\lambda = 10^4$, \textsc{CoDyRA} $50\%$ dense warmup with $\kappa_{\max}=0.005$, \textsc{InfLoRA} DualGPM threshold $0.95 \to 0.99$, and \textsc{VR-WhitenLoRA} $k=64, \beta_0=0.05, c_{\mathrm{clip}}=3.0$.

\section{Complete Per-Order and Per-Task Breakdowns, Sweeps, Wall-Clock Timings, and Task Matrices}
\label{app:extra_results}

\begin{figure*}[t]
\begin{center}
\includegraphics[width=\textwidth]{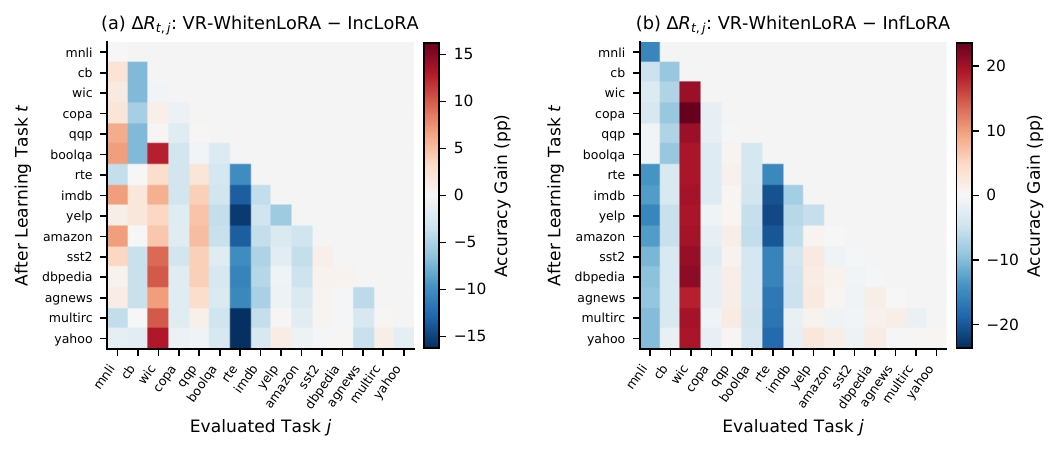}
\end{center}
\caption{Fine-grained $15\times 15$ lower-triangular accuracy difference heatmaps ($R_{t,j}^{\text{Ours}} - R_{t,j}^{\text{Baseline}}$, $\%$) across \textbf{15-Task Order 4} on \texttt{Llama-3.1-8B-Instruct} (\texttt{RdBu\_r}: red indicates positive gain by \textsc{VR-WhitenLoRA}, blue indicates negative difference). \textbf{(a)} \textsc{VR-WhitenLoRA} vs.\ \textsc{IncLoRA}: strong red anti-forgetting bands persist down early columns (\texttt{wic}, \texttt{mnli}, \texttt{qqp}), alongside mild $r=8$ plasticity trade-offs on small NLI datasets (\texttt{cb}, \texttt{rte}). \textbf{(b)} \textsc{VR-WhitenLoRA} vs.\ \textsc{InfLoRA}: $>+20$\,pp sustained plasticity gain on \texttt{wic}.}
\label{fig:app_heatmap}
\end{figure*}

\begin{figure*}[t]
\begin{center}
\includegraphics[width=0.68\textwidth]{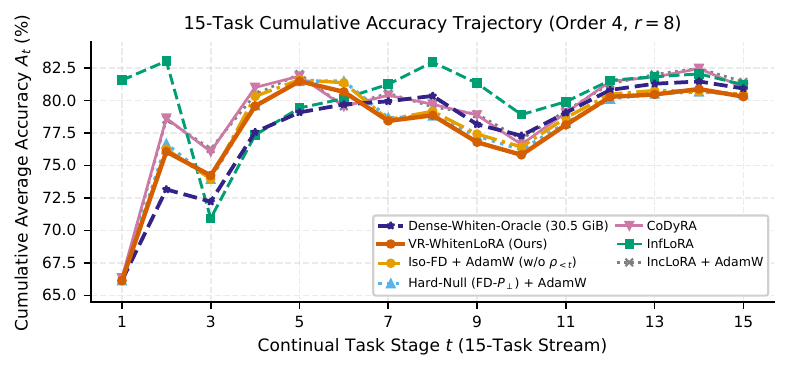}
\end{center}
\caption{Cumulative \textbf{15-Task} average accuracy trajectory $A_t$ ($t = 1,\dots,15$ across \textbf{Order 4}, full $15\times 15$ matrix evaluation at $r=8, k=64$; \textbf{Orders 5--6} use \texttt{diag\_last}, \cref{tab:app_orders_8b}) on \texttt{Llama-3.1-8B-Instruct}. \textsc{VR-WhitenLoRA} ($211.2$\,MiB) closely tracks the $30.5$\,GiB \textsc{Dense-Whiten-Oracle} throughout the 15-task stream while avoiding \textsc{InfLoRA}'s frozen-$\mathbf{A}_t$ plasticity drop.}
\label{fig:app_long15_traj}
\end{figure*}

\Cref{tab:app_orders_8b,tab:app_orders_scale} report complete per-order accuracies and backward transfer across \textbf{Orders 1--3} (\textbf{Standard CL}) and \textbf{Orders 4--6} (\textbf{15-Task}) on \texttt{Llama-3.1-8B-Instruct}, \texttt{Qwen2.5-3B-Instruct}, and \texttt{Llama-3.2-1B-Instruct}, while \cref{tab:app_trace_tasks} provides the complete per-task final score breakdown ($R_{8,1},\dots,R_{8,8}$) and diagonal plasticity (\textbf{LA}) across the $8$-task \textbf{TRACE} generative stream on \texttt{Llama-3.1-8B-Instruct}, including all causal mechanism, optimizer, and robustness variants. On item-paired post-\textbf{TRACE GSM8K} evaluation ($n=500$ shared problems, $10{,}000$ paired bootstrap resamples and exact two-sided McNemar test), restoring $\boldsymbol{\rho}_{<t}$ on \texttt{Llama-3.1-8B} improves over \textsc{Iso-FD} by $+6.20$\,pp ($95\%$ CI $[+3.00, +9.40]$\,pp, $52$ vs.\ $21$ discordant items, $p = 3.71\times 10^{-4}$), over \textsc{Hard-Null} by $+7.80$\,pp ($95\%$ CI $[+4.60, +11.20]$\,pp, $57$ vs.\ $18$, $p = 7.24\times 10^{-6}$), over \textsc{Diagonal-Only} ($k=0$) by $+27.60$\,pp ($157$ vs.\ $19$, $p = 3.29\times 10^{-28}$), and over \textsc{Shuffled-$\boldsymbol{\rho}$} by $+7.60$\,pp ($60$ vs.\ $22$, $p = 3.23\times 10^{-5}$, whereas \textsc{Shuffled-$\boldsymbol{\rho}$} and \textsc{Iso-FD} show no difference at $25$ vs.\ $32$, $p = 0.427$). Restoring $\boldsymbol{\rho}_{<t}$ solely on \texttt{down\_proj} (\textsc{Down-Only $\boldsymbol{\rho}$}) improves over \textsc{Iso-FD} by $+3.60$\,pp ($33$ vs.\ $15$, $p = 0.0133$), while dual-factor \textsc{VR-Whiten}+\texttt{Muon} improves over \textsc{IncLoRA}+\texttt{Muon} by $+14.40$\,pp ($105$ vs.\ $33$, $p = 6.09\times 10^{-10}$) and over \textsc{VR-Whiten}+\texttt{AdamW} by $+4.40$\,pp ($61$ vs.\ $39$, $p = 0.0352$). By contrast, varying $c_{\mathrm{clip}} \in \{1.5, 5.0, \infty\}$ ($p \ge 0.21$), $\beta_0 \in \{0.01, 0.20\}$ ($p \ge 0.061$, all $p < 4\times 10^{-4}$ over \textsc{Iso-FD}), or \texttt{Kaiming-Uniform} initialization ($38$ vs.\ $26$, $p = 0.169$) shows no statistically significant \textbf{GSM8K} degradation relative to the default configuration. Parallel gains hold on \texttt{Llama-3.2-1B} ($+3.60$\,pp vs.\ \textsc{Iso-FD}, $p = 0.0079$; $+3.20$\,pp vs.\ \textsc{Hard-Null}, $p = 0.0139$) and over \textsc{IncLoRA}/\textsc{InfLoRA} on \texttt{Qwen2.5-3B} ($+8.80\text{--}9.60$\,pp, $p < 2\times 10^{-4}$, whereas \textsc{VR-WhitenLoRA} $72.20\%$ and \textsc{Iso-FD} $72.00\%$ tie at $21$ vs.\ $20$ discordant items near the $72.40\%$ pretrained ceiling). \Cref{tab:app_sweeps} details the full sweep over LoRA rank $r \in \{4,8,16,32\}$, sketch rank $k \in \{16,32,64,128,256\}$, and auxiliary schedule/clipping variants; \cref{tab:app_wallclock} reports standard-batch step latencies and end-to-end wall-clock times across \textbf{Standard CL}, \textbf{15-Task}, and \textbf{TRACE}; and \cref{tab:app_surrogate_diag} summarizes the offline $32$-layer dense second-moment diagnostics across clipping modes, realized drift ratios, calibration sample budgets, and all four shared block streams (\texttt{attn\_in}, \texttt{o\_in}, \texttt{mlp\_in}, \texttt{down\_in}). On cross-scale residual telemetry, SwiGLU \texttt{down\_proj} uncaptured FD variance reaches $72.94\%$ on \texttt{Qwen2.5-3B} \textbf{TRACE} ($75.93\%\text{--}76.95\%$ on \textbf{15-Task}) and $70.84\%$ on \texttt{Llama-3.2-1B} \textbf{TRACE} ($70.34\%\text{--}73.30\%$ on \textbf{15-Task}). Finally, \cref{fig:app_heatmap} visualizes the $15\times 15$ lower-triangular accuracy difference matrices on \textbf{Order 4}, and \cref{fig:app_long15_traj} shows the cumulative \textbf{15-Task} accuracy trajectory on \textbf{Order 4} (full $15\times 15$ evaluation).

\begin{table*}[t]
\caption{Complete per-order Average Accuracy (\textbf{AA}, $\%$) and Backward Transfer (\textbf{BWT}, $\%$) across \textbf{Standard CL} (\textbf{Orders 1--3}) and \textbf{15-Task} (\textbf{Orders 4--6}) on \texttt{Llama-3.1-8B-Instruct}. Top-2 in the main $<\!24$\,GiB continual block are \textbf{bold}/\underline{underlined}: \textsc{VR-WhitenLoRA} wins all \textbf{3/3} \textbf{Standard CL} orders over published baselines, while internal un-restored sketch ablations (\textsc{Hard-Null}, \textsc{Iso-FD}; bottom block) trade lower \textbf{Std-CL BWT} ($+0.09\%/+0.16\%$ vs.\ $+0.38\%$) and $-6.20\text{--}7.80$\,pp \textbf{GSM8K} (\cref{tab:ablation_opt}a) for $+0.15\text{--}0.19$\,pp \textbf{AA}.}
\label{tab:app_orders_8b}
\vskip 0.06in
\begin{center}
\begin{small}
\setlength{\tabcolsep}{4.0pt}
\resizebox{\textwidth}{!}{%
\begin{tabular}{l ccccc ccccc}
\toprule
 & \multicolumn{5}{c}{\textbf{Standard CL Benchmark (O1--O3)}} & \multicolumn{5}{c}{\textbf{15-Task Long-Sequence Benchmark (O4--O6)}} \\
\cmidrule(lr){2-6} \cmidrule(lr){7-11}
\textbf{Method} & \textbf{Order 1} & \textbf{Order 2} & \textbf{Order 3} & \textbf{Avg.\ AA} & \textbf{BWT} & \textbf{Order 4} & \textbf{Order 5} & \textbf{Order 6} & \textbf{Avg.\ AA} & \textbf{BWT} \\
\midrule
Multi-Task Joint (\textsc{MTL})
   & 78.66 
   & ---
   & ---
   & 78.66 
   & +0.00 
   & 84.75 
   & ---
   & ---
   & 84.75 
   & +0.00 
  \\
\textsc{Dense-Whiten-Oracle} (30.5\,GiB)
   & ---
   & ---
   & ---
   & ---
   & ---
   & 80.92 
   & ---
   & ---
   & 80.92 
   & +1.37 
  \\
\midrule
\textsc{IncLoRA} + \texttt{AdamW}
   & 76.95 
   & \underline{77.00} 
   & 75.00 
   & 76.32$_{\pm 1.14}$ 
   & -2.45$_{\pm 1.50}$ 
   & 81.43 
   & \underline{82.66} 
   & 80.51 
   & 81.53$_{\pm 1.08}$ 
   & -0.58$_{\pm 0.42}$ 
  \\
\textsc{LoRA+} ($\eta_B\!=\!16\eta_A$)
   & 32.57 
   & 59.07 
   & 46.34 
   & 45.99$_{\pm 13.26}$ 
   & -27.14$_{\pm 12.08}$ 
   & 12.61 
   & 41.03 
   & 13.93 
   & 22.53$_{\pm 16.04}$ 
   & -37.50$_{\pm 21.16}$ 
  \\
\textsc{IncLoRA} + \texttt{Muon}
   & 70.69 
   & 75.55 
   & 71.24 
   & 72.50$_{\pm 2.66}$ 
   & -4.16$_{\pm 3.82}$ 
   & \textbf{81.79} 
   & 80.14 
   & 78.70 
   & 80.21$_{\pm 1.55}$ 
   & \underline{+0.57}$_{\pm 1.60}$ 
  \\
\textsc{EWC-LoRA}
   & \underline{77.05} 
   & 76.70 
   & 75.10 
   & 76.29$_{\pm 1.04}$ 
   & -2.27$_{\pm 0.81}$ 
   & 81.42 
   & \textbf{83.49} 
   & \underline{80.95} 
   & \textbf{81.96}$_{\pm 1.35}$ 
   & +0.05$_{\pm 0.16}$ 
  \\
\textsc{O-LoRA}
   & 76.40 
   & 76.70 
   & 76.95 
   & \underline{76.69}$_{\pm 0.28}$ 
   & \underline{+0.07}$_{\pm 0.47}$ 
   & \underline{81.64} 
   & 82.00 
   & 78.58 
   & 80.74$_{\pm 1.88}$ 
   & -1.07$_{\pm 1.51}$ 
  \\
\textsc{InfLoRA}
   & 72.85 
   & 72.75 
   & \underline{77.15} 
   & 74.25$_{\pm 2.52}$ 
   & +0.02$_{\pm 0.49}$ 
   & 81.22 
   & 79.67 
   & 73.27 
   & 78.05$_{\pm 4.21}$ 
   & -2.67$_{\pm 2.91}$ 
  \\
\textsc{SLAO}
   & 76.40 
   & 76.50 
   & 76.15 
   & 76.35$_{\pm 0.18}$ 
   & -0.02$_{\pm 0.40}$ 
   & 81.18 
   & 82.57 
   & \textbf{81.63} 
   & \underline{81.79}$_{\pm 0.71}$ 
   & \textbf{+1.44}$_{\pm 0.27}$ 
  \\
\textsc{CoDyRA}
   & 76.90 
   & 76.90 
   & 74.95 
   & 76.25$_{\pm 1.13}$ 
   & -2.65$_{\pm 1.04}$ 
   & 81.01 
   & 82.64 
   & 80.54 
   & 81.40$_{\pm 1.10}$ 
   & -0.75$_{\pm 0.11}$ 
  \\
\rowcolor{gray!12}
\textbf{\textsc{VR-WhitenLoRA} (Ours)}
   & \textbf{77.50} 
   & \textbf{77.86} 
   & \textbf{78.11} 
   & \textbf{77.82}$_{\pm 0.30}$ 
   & \textbf{+0.38}$_{\pm 0.14}$ 
   & 80.30 
   & 81.83 
   & 79.61 
   & 80.58$_{\pm 1.14}$ 
   & +0.43$_{\pm 0.90}$ 
  \\
\midrule
\multicolumn{11}{l}{\emph{Internal matched-\texttt{AdamW} un-restored sketch ablations ($208.0$\,MiB state; Rungs 2--3 vs.\ Ours above, \cref{tab:ablation_opt}a)}} \\
Rung 2: \textsc{Hard-Null} ($\text{FD-}\mathbf{P}_\perp$) + \texttt{AdamW}
   & 78.06 
   & 78.11 
   & 77.86 
   & 78.01$_{\pm 0.13}$ 
   & +0.09$_{\pm 0.43}$ 
   & 80.46 
   & 82.23 
   & 79.85 
   & 80.85$_{\pm 1.23}$ 
   & +0.47$_{\pm 1.00}$ 
  \\
Rung 3: \textsc{Iso-FD} (w/o $\boldsymbol{\rho}_{<t}$) + \texttt{AdamW}
   & 78.01 
   & 78.21 
   & 77.71 
   & 77.97$_{\pm 0.25}$ 
   & +0.16$_{\pm 0.21}$ 
   & 80.49 
   & 82.13 
   & 79.96 
   & 80.86$_{\pm 1.13}$ 
   & +0.38$_{\pm 0.85}$ 
  \\
\bottomrule
\end{tabular}%
}
\end{small}
\end{center}
\end{table*}

\begin{table*}[t]
\caption{Per-order Average Accuracy (\textbf{AA}, $\%$) breakdown across \textbf{Orders 1--3} (\textbf{Standard CL}) and \textbf{Orders 4--6} (\textbf{15-Task}) on \texttt{Qwen2.5-3B-Instruct} and \texttt{Llama-3.2-1B-Instruct}.}
\label{tab:app_orders_scale}
\vskip 0.06in
\begin{center}
\begin{small}
\setlength{\tabcolsep}{4.2pt}
\resizebox{\textwidth}{!}{%
\begin{tabular}{ll cccc cccc}
\toprule
 & & \multicolumn{4}{c}{\textbf{Standard CL Benchmark}} & \multicolumn{4}{c}{\textbf{15-Task Long-Sequence Benchmark}} \\
\cmidrule(lr){3-6} \cmidrule(lr){7-10}
\textbf{Backbone} & \textbf{Method} & \textbf{Order 1} & \textbf{Order 2} & \textbf{Order 3} & \textbf{Avg.} & \textbf{Order 4} & \textbf{Order 5} & \textbf{Order 6} & \textbf{Avg.} \\
\midrule
\texttt{Qwen2.5-3B} & \textsc{IncLoRA} + \texttt{AdamW}
   & 72.19 
   & 70.94 
   & 70.79 
   & 71.31$_{\pm 0.77}$ 
   & \underline{77.73} 
   & \underline{78.09} 
   & \underline{76.52} 
   & \underline{77.45}$_{\pm 0.82}$ 
  \\
\texttt{Qwen2.5-3B} & \textsc{IncLoRA} + \texttt{Muon}
   & 60.82 
   & 70.84 
   & 71.54 
   & 67.74$_{\pm 6.00}$ 
   & ---
   & ---
   & ---
   & ---
  \\
\texttt{Qwen2.5-3B} & \textsc{O-LoRA}
   & 71.49 
   & 69.69 
   & 71.14 
   & 70.77$_{\pm 0.96}$ 
   & ---
   & ---
   & ---
   & ---
  \\
\texttt{Qwen2.5-3B} & \textsc{InfLoRA}
   & \textbf{73.90} 
   & \textbf{74.00} 
   & \underline{71.89} 
   & \textbf{73.26}$_{\pm 1.19}$ 
   & \textbf{78.66} 
   & \textbf{79.69} 
   & \textbf{78.71} 
   & \textbf{79.02}$_{\pm 0.58}$ 
  \\
\texttt{Qwen2.5-3B} & \textsc{SLAO}
   & 72.14 
   & 71.19 
   & 70.54 
   & 71.29$_{\pm 0.81}$ 
   & ---
   & ---
   & ---
   & ---
  \\
\texttt{Qwen2.5-3B} & \textsc{CoDyRA}
   & \underline{72.39} 
   & 70.89 
   & 70.89 
   & 71.39$_{\pm 0.87}$ 
   & ---
   & ---
   & ---
   & ---
  \\
\texttt{Qwen2.5-3B} & \textsc{Hard-Null} ($\text{FD-}\mathbf{P}_\perp$)
   & 70.59 
   & 72.19 
   & 71.79 
   & 71.53$_{\pm 0.83}$ 
   & 76.85 
   & 76.73 
   & 74.06 
   & 75.88$_{\pm 1.58}$ 
  \\
\texttt{Qwen2.5-3B} & \textsc{Iso-FD} (w/o $\boldsymbol{\rho}_{<t}$)
   & 70.69 
   & 71.89 
   & \textbf{72.09} 
   & 71.56$_{\pm 0.76}$ 
   & 76.93 
   & 76.64 
   & 74.13 
   & 75.90$_{\pm 1.54}$ 
  \\
\rowcolor{gray!12}
\texttt{Qwen2.5-3B} & \textbf{\textsc{VR-WhitenLoRA} (Ours)}
   & 70.79 
   & \underline{73.05} 
   & \textbf{72.09} 
   & \underline{71.98}$_{\pm 1.13}$ 
   & 77.25 
   & 76.46 
   & 74.58 
   & 76.10$_{\pm 1.37}$ 
  \\
\midrule
\texttt{Llama-3.2-1B} & \textsc{IncLoRA} + \texttt{AdamW}
   & ---
   & ---
   & ---
   & ---
   & 67.78 
   & 66.86 
   & 69.05 
   & 67.89$_{\pm 1.10}$ 
  \\
\texttt{Llama-3.2-1B} & \textsc{InfLoRA}
   & ---
   & ---
   & ---
   & ---
   & 66.97 
   & 66.21 
   & 67.06 
   & 66.75$_{\pm 0.46}$ 
  \\
\texttt{Llama-3.2-1B} & \textsc{Hard-Null} ($\text{FD-}\mathbf{P}_\perp$)
   & ---
   & ---
   & ---
   & ---
   & 68.34 
   & \underline{67.33} 
   & \underline{69.15} 
   & \underline{68.27}$_{\pm 0.91}$ 
  \\
\texttt{Llama-3.2-1B} & \textsc{Iso-FD} (w/o $\boldsymbol{\rho}_{<t}$)
   & ---
   & ---
   & ---
   & ---
   & \underline{68.76} 
   & \textbf{67.70} 
   & \textbf{69.17} 
   & \textbf{68.54}$_{\pm 0.76}$ 
  \\
\rowcolor{gray!12}
\texttt{Llama-3.2-1B} & \textbf{\textsc{VR-WhitenLoRA} (Ours)}
   & ---
   & ---
   & ---
   & ---
   & \textbf{68.86} 
   & 67.19 
   & 68.78 
   & \underline{68.27}$_{\pm 0.94}$ 
  \\
\bottomrule
\end{tabular}%
}
\end{small}
\end{center}
\end{table*}

\begin{table*}[t]
\caption{Complete per-task final performance ($R_{8,j}$, $\%$), diagonal learning plasticity (\textbf{LA}$\uparrow$), and overall score (\textbf{OP}$\uparrow$) across the canonical \textbf{8-Task TRACE} generative stream on \texttt{Llama-3.1-8B-Instruct}. Top-2 in the main $<\!24$\,GiB continual block are \textbf{bold}/\underline{underlined}. Whereas \textsc{O-LoRA} and \textsc{SLAO} retain \textbf{GSM8K} partly by under-fitting long-generation \texttt{MeetingBank} ($44.28\%$ and $42.84\%$), \textsc{VR-WhitenLoRA} maintains full generative plasticity (\textbf{LA} $= 66.51\%$, $59.99\%$ on \texttt{MeetingBank}) alongside $66.08\%$ \textbf{OP}.}
\label{tab:app_trace_tasks}
\vskip 0.06in
\begin{center}
\begin{small}
\setlength{\tabcolsep}{4.2pt}
\resizebox{\textwidth}{!}{%
\begin{tabular}{l cccccccc cc}
\toprule
 & \multicolumn{8}{c}{\textbf{Final Per-Task Score $R_{8,j}$ After Merging All $8$ TRACE Tasks ($\%$)}} & \multicolumn{2}{c}{\textbf{Stream Summary}} \\
\cmidrule(lr){2-9} \cmidrule(lr){10-11}
\textbf{Method} & \textbf{C-STANCE} & \textbf{FOMC} & \textbf{MeetBank} & \textbf{Py150} & \textbf{SciQA} & \textbf{Num-cm} & \textbf{Num-ds} & \textbf{20Min} & \textbf{LA}$\uparrow$ & \textbf{OP}$\uparrow$ \\
\midrule
Zero-Shot Pretrained
   & 55.91 
   & 48.99 
   & 11.88 
   & 20.39 
   & 23.05 
   & 11.11 
   & 20.00 
   & 68.81 
   & 32.52 
   & 32.52 
  \\
\bottomrule
\end{tabular}%
}
\end{small}
\end{center}
\end{table*}

\begin{table*}[t]
\caption{Adapter rank $r$ capacity scaling and Frequent-Directions sketch rank $k$ sensitivity on \texttt{Llama-3.1-8B-Instruct} (\textbf{15-Task Order 4}). At $r=32$ (fixed $\alpha/r=2$, shared LR), unconstrained \textsc{IncLoRA} degrades across both plasticity and forgetting ($\text{AA}\!:\! 82.27\% \to 78.22\%$, $\text{LA}\!:\! 82.36\% \to 78.73\%$, $\text{Fgt}\!:\! 0.90\% \to 2.56\%$), whereas \textsc{VR-WhitenLoRA} scales steadily across $r=8\to 32$ to $82.28\%$ ($+4.06$\,pp lead at $r=32$, $\text{BWT}=+2.62\%$, $\text{Fgt}=0.44\%$).}
\label{tab:app_sweeps}
\vskip 0.06in
\begin{center}
\begin{small}
\setlength{\tabcolsep}{4.8pt}
\resizebox{\textwidth}{!}{%
\begin{tabular}{l r cccc cc}
\toprule
\textbf{Sweep Setting} & \textbf{State (MiB)} & \textbf{AA}$\uparrow$ & \textbf{LA}$\uparrow$ & \textbf{BWT}$\uparrow$ & \textbf{Fgt}$\downarrow$ & $\|\Delta\mathbf{W}_t\|_F$ & $\mathrm{erank}_2(\Delta\mathbf{W}_t)$ \\
\midrule
\multicolumn{8}{l}{\emph{(a) Adapter rank $r \in \{4, 8, 16, 32\}$ capacity scaling at fixed $\alpha/r = 2, k = 64$}} \\
\textsc{IncLoRA} + \texttt{AdamW} ($r=4$)
   & 0.0 
   & 80.65 
   & 80.08 
   & +0.61 
   & 1.67 
   & 2.24 
   & 2.81 
  \\
\bottomrule
\end{tabular}%
}
\end{small}
\end{center}
\end{table*}

\begin{table*}[t]
\caption{Standard-batch step latency and end-to-end full-stream wall-clock runtime on \texttt{Llama-3.1-8B-Instruct} ($48$\,GB RTX~6000~Ada, effective batch size $64$). Complementing the constrained $\text{micro\_bs}=2$ checkpointed profile in \cref{tab:overhead_24g} (where per-step $\mathbf{A}_{\mathrm{eff},t}$ leaf caching matches \textsc{IncLoRA} within $0.1\%$), standard-batch training (\textbf{Std-CL} and \textbf{15-Task} at $\text{micro\_bs}=8$; \textbf{TRACE} at $\text{micro\_bs}=4$) incurs $\le\!0.56\%$ step-time overhead relative to \textsc{IncLoRA} ($-0.53\%$ to $+0.56\%$), while finishing $1.06\text{--}1.67\times$ faster end-to-end than \textsc{InfLoRA} and $1.39\text{--}2.10\times$ faster than \textsc{EWC-LoRA}. \textbf{15-Task} reports matched \texttt{diag\_last} orders (\textbf{Order~5 / Order~6}; Order~4 includes full $15\times 15$ matrix evaluation). \textbf{TRACE} wall time for \textsc{IncLoRA} and \textsc{VR-WhitenLoRA} includes $9$ intermediate \textbf{MMLU-mini} trajectory probes.}
\label{tab:app_wallclock}
\vskip 0.06in
\begin{center}
\begin{small}
\setlength{\tabcolsep}{4.6pt}
\resizebox{\textwidth}{!}{%
\begin{tabular}{l cc cc cc cc}
\toprule
 & \multicolumn{2}{c}{\textbf{Std-CL (O1--O3 Avg.)}} & \multicolumn{2}{c}{\textbf{15-Task (Order~5)}} & \multicolumn{2}{c}{\textbf{15-Task (Order~6)}} & \multicolumn{2}{c}{\textbf{8-Task TRACE}} \\
\cmidrule(lr){2-3} \cmidrule(lr){4-5} \cmidrule(lr){6-7} \cmidrule(lr){8-9}
\textbf{Method} & \textbf{Step (ms)} & \textbf{Wall (s)} & \textbf{Step (ms)} & \textbf{Wall (s)} & \textbf{Step (ms)} & \textbf{Wall (s)} & \textbf{Step (ms)} & \textbf{Wall (s)} \\
\midrule
\textsc{IncLoRA} + \texttt{AdamW}
   & 4094.1 
   & 377.9 
   & 3741.7 
   & 1350.6 
   & 3651.8 
   & 1368.9 
   & 4405.5 
   & 3944.4 
  \\
\textsc{O-LoRA}
   & 4114.1 
   & 381.2 
   & 3817.0 
   & 1361.7 
   & 3723.8 
   & 1381.4 
   & 4446.6 
   & 3492.0 
  \\
\textsc{InfLoRA}
   & 4093.3 
   & 703.9 
   & 3746.1 
   & 2612.6 
   & 3674.0 
   & 2656.3 
   & 4380.0 
   & 4463.3 
  \\
\textsc{EWC-LoRA}
   & 6294.0 
   & 804.0 
   & 5951.5 
   & 3276.3 
   & 5786.2 
   & 3350.1 
   & 6552.4 
   & 5863.1 
  \\
\rowcolor{gray!12}
\textbf{\textsc{VR-WhitenLoRA} (Ours)}
   & \textbf{4072.3} 
   & 421.9 
   & 3762.5 
   & 1566.6 
   & 3666.6 
   & 1597.1 
   & 4408.3 
   & 4230.5 
  \\
\bottomrule
\end{tabular}%
}
\end{small}
\end{center}
\end{table*}

\begin{table*}[t]
\caption{Offline $32$-layer dense second-moment diagnostics on \texttt{Llama-3.1-8B-Instruct} (terminal stream statistics across all $32$ blocks on frozen base activations, complementing the online $5$-probe-layer trajectory across \textbf{Orders~4--6} in \cref{fig:e2_mechanism}b): (a) pre- vs.\ post-clipping uncaptured FD coordinate variance across $k \in \{16..256\}$ on \textbf{8-Task TRACE} ($T=8$) and \textbf{15-Task Order~4} ($T=15$); (b) realized historical drift ratio $\eta_{\mathrm{drift}}(\Delta\mathbf{W}_t)$ (\cref{cor:surrogate_drift}) and unclipped drift against boundary-accumulated dense $\boldsymbol{\Sigma}_{<t}$ across probed layers (\texttt{L1, L8, L16, L24, L32}; Tasks $2\text{--}4$); (c) calibration sample knee $N_{\mathrm{cal}} \in \{64..900\}$ (standalone $128$-hook diagnostic pass at $\text{batch}=16$, vs.\ $12.1$\,s fused $\text{batch}=8$ pass in \cref{tab:overhead_24g}); and (d) $4$-stream $32$-layer surrogate fidelity at $k=64$, including off-diagonal tail spectral ratio $\|\mathbf{E}_{\mathrm{off}}\|_2 / \|\boldsymbol{\Sigma}_{<t}\|_2$.}
\label{tab:app_surrogate_diag}
\vskip 0.06in
\begin{center}
\begin{small}
\setlength{\tabcolsep}{4.0pt}
\resizebox{\textwidth}{!}{%
\begin{tabular}{l cc cc cc cc}
\toprule
\multicolumn{9}{l}{\emph{(a) 32-layer uncaptured FD coordinate variance ($\sum_j \rho_{<T,j} / \sum_j \bar{v}_{<T,j}$, $\%$): $3\times$ token-norm soft-clipping vs.\ unclipped ($c_{\mathrm{clip}}\to\infty$)}} \\
 & \multicolumn{2}{c}{\textbf{TRACE \texttt{down\_proj}}} & \multicolumn{2}{c}{\textbf{TRACE \texttt{gate/up\_proj}}} & \multicolumn{2}{c}{\textbf{15-Task \texttt{down\_proj}}} & \multicolumn{2}{c}{\textbf{15-Task \texttt{gate/up\_proj}}} \\
\cmidrule(lr){2-3} \cmidrule(lr){4-5} \cmidrule(lr){6-7} \cmidrule(lr){8-9}
\textbf{Sketch Rank \& Clipping Mode} & \textbf{Mean$_{\pm\text{SD}}$} & \textbf{Median} & \textbf{Mean$_{\pm\text{SD}}$} & \textbf{Median} & \textbf{Mean$_{\pm\text{SD}}$} & \textbf{Median} & \textbf{Mean$_{\pm\text{SD}}$} & \textbf{Median} \\
\bottomrule
\end{tabular}%
}
\end{small}
\end{center}
\end{table*}

\end{document}